\documentclass[10pt,twocolumn,letterpaper]{article}

\usepackage[pagenumbers]{cvpr} %

\usepackage{iftex}
\ifXeTeX\usepackage[T1]{fontenc}\else\usepackage[T1,OT1]{fontenc}\DeclareTextSymbolDefault{\textquotedbl}{T1}\DeclareTextSymbolDefault{\textbar}{T1}\fi

\usepackage{multirow,makecell,adjustbox,colortbl}
\usepackage{tikz}   %
\usetikzlibrary{arrows.meta,decorations.pathreplacing,positioning,calc}
\usepackage{pgfplots}\pgfplotsset{compat=1.18}   %
\usepackage{capt-of}   %
\usepackage{xspace}
\usepackage{etoc}
\definecolor{ucsC}{HTML}{DCE8FB}\definecolor{ovoC}{HTML}{FCE6D4}   %
\newcommand{\method}{LiveSpace\xspace} %

\usepackage{pifont}

\usepackage{listings}
\ifXeTeX\newcommand{\lstemdash}{\textemdash}\else\newcommand{\lstemdash}{{\fontencoding{OT1}\fontfamily{ptm}\selectfont\textemdash}}\fi
\usepackage[most]{tcolorbox}
\newtcblisting{promptbox}{enhanced, listing only,
  colback=RoyalBlue!3, colframe=RoyalBlue!55!black, boxrule=0.5pt, arc=1.5pt,
  left=1mm, right=1mm, top=1mm, bottom=0.5mm, before skip=2pt, after skip=6pt,
  listing options={}, after skip=4pt}
\newtcolorbox{promptframe}{enhanced, colback=RoyalBlue!3, colframe=RoyalBlue!55!black, boxrule=0.5pt, arc=1.5pt,
  left=1mm, right=1mm, top=1mm, bottom=0.5mm, before skip=2pt, after skip=4pt}
\newcommand{\promptrole}[1]{{\ttfamily\scriptsize #1}\par\vspace{1pt}}

\definecolor{cvprblue}{rgb}{0.21,0.49,0.74}
\usepackage[pagebackref,breaklinks,colorlinks,allcolors=cvprblue]{hyperref}

\def\confName{CVPR}
\def\confYear{2027}

\title{\method: Online Spatial Memory and Real-Time Reasoning\\for Streaming Spatial Intelligence}   %

\author{Youngbeom Yoo$^{1}$ \qquad Seoung Wug Oh$^{2}$ \qquad Seon Joo Kim$^{1}$\\[4pt]
$^{1}$Yonsei University \qquad $^{2}$Adobe Research
}   %

\begin{document}
\twocolumn[{\renewcommand\twocolumn[1][]{#1}\maketitle\vspace{0.4em}}]
{\renewcommand{\thefootnote}{}\footnotetext{\noindent\hspace*{-1.5em}Project Page: \mbox{\url{https://youngbeomyoo.github.io/LiveSpace/}}}}   %
\etocdepthtag.toc{mtbody}   %
\begin{abstract}
Wearable assistants and embodied robots must answer spatial questions from continuous video streams, including questions about objects and places no longer in view.
Processing the entire observation history for each query is impractical, while uniform frame sampling may miss relevant observations.
Moreover, retrieving visual evidence alone may not provide the persistent spatial information needed to reason across time and changing viewpoints.
We present \textbf{\method}, a training-free framework that combines online spatial memory construction with query-aware reasoning.
As video arrives, \method\ uses monocular geometry and object detection to incrementally build a spatial memory of persistent 3D object instances, their spatial histories, and camera trajectories, alongside a temporal index of scene observations.
At query time, a plan--retrieve--answer procedure identifies the evidence required by each question, retrieves relevant temporal windows and spatial memory readouts, and assembles them into a compact context for a frozen MLLM under a bounded answering-input budget.
Experiments on UCS-Bench and OVO-S-Bench show that \method\ improves accuracy over uniform frame sampling with the same frozen MLLM, while supporting online memory construction at the incoming stream rate and low-latency responses.
Further analyses show that temporal evidence retrieval and persistent spatial memory provide complementary benefits for spatial reasoning.
\end{abstract}
    
\section{Introduction}
\begin{figure}[t]
\centering
\includegraphics[width=0.76\linewidth]{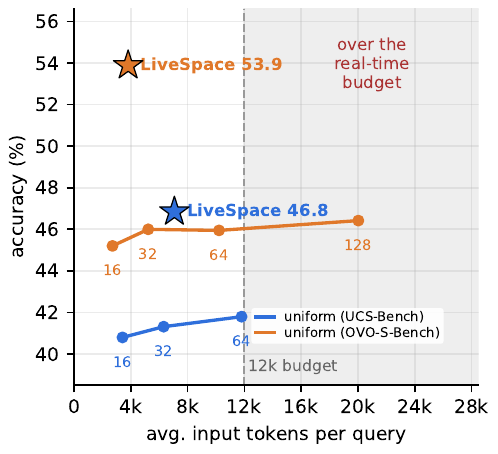}   %
\caption{\textbf{Accuracy vs.\ Input Tokens per Query.} With the same frozen Qwen3.5-9B, more uniform frames barely help and soon exceed the 12k-token answering-input budget, while \method\ answers from a causally built memory within the budget.}
\label{fig:teaser}
\vspace{-0.6em}   %
\end{figure}

\label{sec:intro}
Multimodal large language models (MLLMs)~\cite{openai2026gpt54,google2026gemini31pro,qwen35} have advanced video understanding, enabling applications such as wearable assistants, augmented reality, and embodied robotics.
Unlike offline video understanding, these applications require continuous perception and spatial reasoning over observations available at any given moment~\cite{videollmonline,ovobench,streamingbench}.
For example, answering ``Where is the white cup relative to me now?'' after a user has moved away from it requires relating past observations to the user's current position and orientation~\cite{ovosbench,ucsbench,ostbench}.
Such interactions also demand low response latency~\cite{flashvstreamrt}.

As video streams grow, processing the entire observation history for every query becomes impractical.
Uniform frame sampling limits the visual input but may miss brief observations relevant to a question.
Increasing the number of sampled frames yields limited accuracy gains while substantially increasing input size (\cref{fig:teaser}).
This motivates retrieving question-relevant temporal evidence rather than uniformly distributing the input budget across the observed history~\cite{rekv,hermes,videoem}.

However, retrieving relevant observations alone may not be sufficient for spatial reasoning.
Questions about previously observed objects and places require spatial relationships across time and viewpoints, which can be costly and unreliable to recover from limited frames at query time~\cite{ovosbench,disjoint3dqa}.
A streaming system therefore needs persistent spatial memory that maintains object locations, spatial histories, and camera trajectories as observations arrive~\cite{remembr,daaam,conceptgraphs,hydra,khronos}.

Maintaining spatial memory alone, however, does not ensure responsive question answering.
Different questions require different evidence: locating a previously observed object may depend on its stored position relative to the user, while recalling an earlier interaction may require observations from a particular time interval.
Existing streaming models and spatial memory systems employ visual memory compression, structured spatial representations, and question-conditioned retrieval~\cite{remembr,daaam,ucsbench,stream3dvlm,flashvstreamrt}.
A central challenge is to jointly support online spatial memory construction and question-specific access to temporal and spatial evidence under low-latency response constraints.

\begin{figure*}[t]
  \centering
  \includegraphics[width=\linewidth]{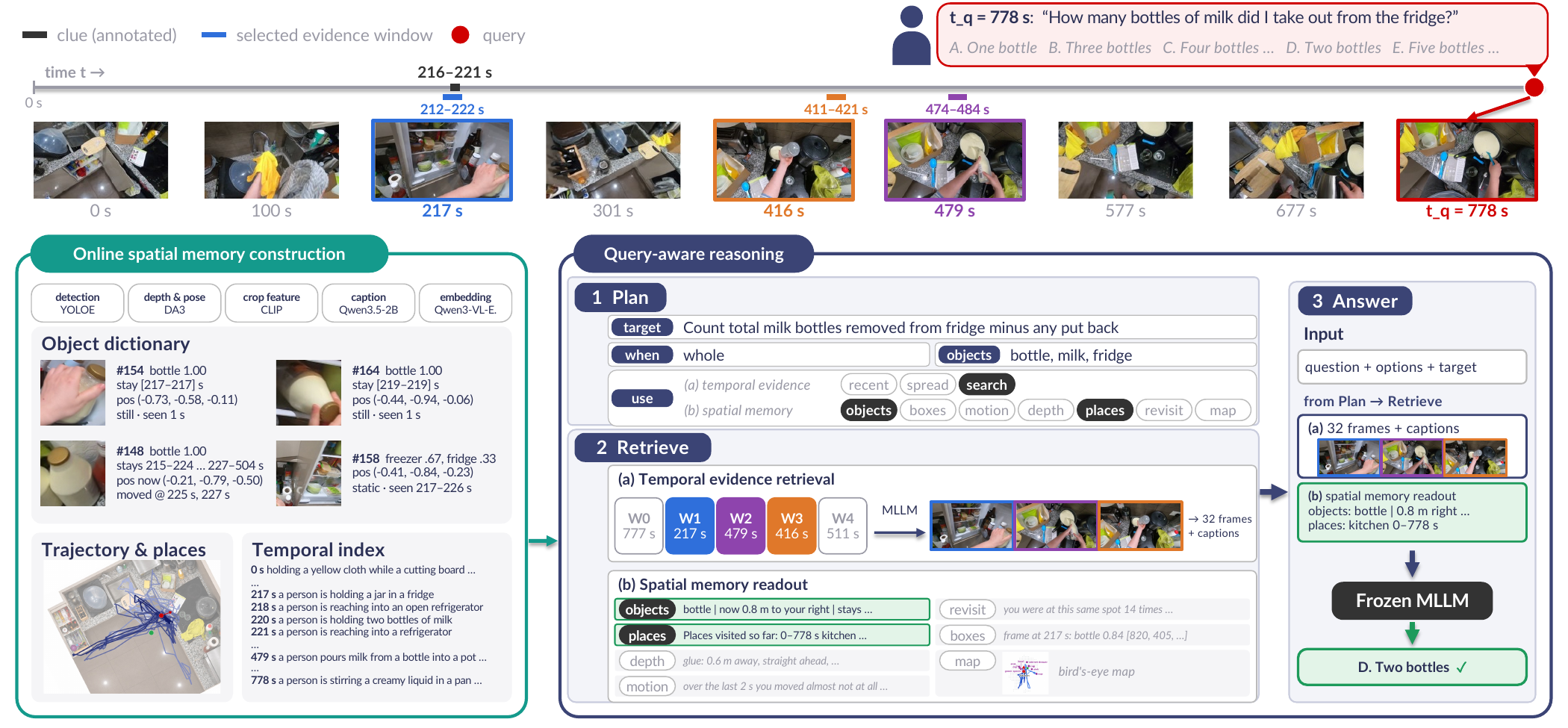}
  \caption{\textbf{Overview of \method.} Top: an example question asked at $t_q{=}778$\,s of a kitchen stream, with the annotated clue and the selected evidence windows on the timeline. Left: parallel modules update the online spatial memory every second from the frames observed so far. Right: query-aware reasoning at $t_q$ with a frozen MLLM. (1)~\emph{Plan}: the required evidence is determined from the question alone. (2)~\emph{Retrieve}: (a)~temporal evidence, frames from the evidence windows that the MLLM selects among the embedding candidates, and (b)~a spatial memory readout rendered as text or a map. (3)~\emph{Answer}: the MLLM answers from the assembled input within the answering-input budget $B$. The plan requests the highlighted sources; the others are shown for illustration.}
  \label{fig:overview}
\end{figure*}

We introduce \textbf{\method}, a training-free framework for streaming spatial intelligence that combines online spatial memory construction with query-aware reasoning (\cref{fig:overview}).
\method\ incrementally maintains persistent object instances, their spatial histories, camera trajectories, and a temporal index of scene observations.
These records support both retrieval of relevant past observations and spatial reasoning across changing viewpoints.
At query time, a plan--retrieve--answer procedure identifies the required evidence sources, retrieves relevant temporal windows and spatial memory readouts, and assembles them into a compact context for a frozen MLLM under a bounded answering-input budget.
Temporal retrieval combines embedding-based candidate search with MLLM-guided window selection, while spatial memory readouts provide user-centric descriptions or bird's-eye-view maps when needed.
Together, these paths provide complementary evidence without processing the accumulated observation history.

Experiments on UCS-Bench~\cite{ucsbench} and OVO-S-Bench~\cite{ovosbench} demonstrate improved accuracy over uniform frame sampling with the same frozen MLLM, together with stream-rate memory construction and low-latency responses.

Our contributions are summarized as follows:
\begin{itemize}
  \item \textbf{Online spatial memory construction.} We develop a causal memory that preserves spatial information across changing viewpoints while maintaining a temporal index for retrieving relevant past observations, supporting both forms of evidence as the stream arrives.
  \item \textbf{Query-aware reasoning.} We introduce a plan--retrieve--answer procedure that determines the evidence required by each question and selectively combines temporal observations with spatial memory readouts under a bounded answering-input budget.
  \item \textbf{Responsive streaming spatial QA.} We demonstrate that \method\ improves accuracy over uniform frame sampling with the same frozen MLLM while supporting stream-rate memory construction and low average complete-response latency.
\end{itemize}

\section{Related Work}
\label{sec:related}

\paragraph{Streaming spatial intelligence.}
Spatial understanding requires reasoning across time and changing viewpoints, often beyond the current field of view.
Recent benchmarks have extended spatial reasoning from offline settings~\cite{vsibench,yin2025spatial,yang2026mmsi,lin2025mmsi} to online and streaming environments~\cite{ovosbench,ostbench,ucsbench}.
UCS-Bench~\cite{ucsbench} focuses on user-centric spatial relationships across changing viewpoints, while OVO-S-Bench~\cite{ovosbench} evaluates streaming spatial reasoning from instantaneous perception to allocentric mapping.
However, these benchmarks primarily evaluate reasoning accuracy, whereas interactive streaming applications also require timely responses to user queries.
We therefore consider complete-response latency and online memory construction cost alongside spatial reasoning accuracy.

\paragraph{Streaming and spatial MLLMs.}
Streaming specialized MLLMs~\cite{videollmonline,flashvstreamrt,dispider,huang2025onlinevideounderstandingovbench,rekv,hermes,streamingtom,timechatonline,simplestream} address growing visual histories through incremental memory updates, visual token compression, and selective retrieval.
Flash-VStream~\cite{flashvstreamrt} further emphasizes low-latency interaction with a one-second response criterion.
In parallel, spatially specialized MLLMs~\cite{spatialmllm,vlm3r,vst,cambrians,cai2026scaling} improve geometric and spatial reasoning, but typically operate on offline inputs.
Stream3D-VLM~\cite{stream3dvlm} bridges these directions through learned geometric integration and visual token compression for real-time spatial understanding.
In contrast, \method\ uses a training-free approach that maintains explicit spatial memory and selectively retrieves temporal and spatial evidence at query time.

\paragraph{Spatial memory systems.}
Spatial memory has been studied across 3D scene mapping, dynamic environment modeling, and long-term egocentric understanding~\cite{hydra,conceptgraphs,khronos,conceptfusion,dynamem,grapheqa,laeqa,amego,osnom,vmp}.
ReMEmbR~\cite{remembr} retrieves spatially and temporally indexed video captions, while DAAAM~\cite{daaam} constructs a real-time 4D scene graph for memory-based reasoning.
DirectMe~\cite{ucsbench} maintains an evolving egocentric spatial memory with question-conditioned retrieval, and concurrent work LEDGER~\cite{chaudhari2026never} maintains object locations, movement histories, and contextual descriptions.
Building on these approaches, \method\ combines persistent spatial memory with question-relevant visual observations through a plan--retrieve--answer procedure.
Its temporal retrieval further selects evidence windows with an MLLM, and its answering stage operates under a bounded input budget.

\section{Method}
\label{sec:method}

\method\ consists of two complementary components: online spatial memory construction and query-aware reasoning (\cref{fig:overview}).
As an egocentric video stream arrives, \method\ incrementally maintains a structured memory of objects, their spatial histories, the camera trajectory, and scene observations.
At query time, it identifies the required visual and spatial evidence and assembles a compact context for a frozen MLLM.
Together, these components enable selective evidence access without processing all past observations.   %

\subsection{Problem setting}
\label{sec:setting}

We consider an egocentric video stream in which questions can arrive at arbitrary times.
Both memory construction and question answering are causal: a question asked at $t_q$ is answered using only observations available up to $t_q$.

The system must satisfy two operational requirements.
First, memory construction must keep pace with the incoming video stream.
Second, the system must deliver complete answers with low latency throughout the stream.

To support efficient query-time reasoning, we constrain the final answering MLLM's input to a configurable token budget $B$, independent of video duration.
We separately evaluate answering-input cost and complete-response latency, including planning and retrieval.

\subsection{Online spatial memory construction}
\label{sec:memory}
\paragraph{Memory representation.}
\method\ maintains three components: (1)~an object dictionary containing persistent instances, their 3D locations and observation histories; (2)~the camera trajectory, represented by per-second poses, and visited places; and (3)~a temporal index containing per-second scene captions and their embeddings, along with frame embeddings.
The first two maintain spatial information for reasoning across viewpoints, while the third enables retrieval of relevant moments and their visual observations (\cref{sec:plan}).

\paragraph{Memory construction.}
\method\ employs parallel modules to process incoming RGB frames.
Depth Anything 3 (DA3)~\cite{da3} estimates depth and camera poses.
\mbox{YOLOE-26}~\cite{yoloe,yolo26} detects objects, while CLIP~\cite{clip} extracts visual features from their crops.
Qwen3.5-2B~\cite{qwen35} generates per-second scene captions, and Qwen3-VL-Embedding~\cite{qwen3vlemb} encodes frames and captions for temporal retrieval.
Object locations and camera poses are stored in a shared metric 3D coordinate frame.
The frame is anchored at the first camera, and its vertical axis is estimated from horizontal surfaces.
Detected objects are lifted into this frame by back-projecting depth within their bounding boxes using the estimated camera poses.
They are then matched to previously observed object instances based on spatial proximity, visual similarity, and semantic-label evidence.
Each instance stores an appearance feature averaged over recent object crops, a distribution over detected labels, and timestamped 3D positions.
Observations are grouped into \emph{stays}, each representing a period when an object is observed near the same location.
The memory records location changes between stays and retains instances even when they are out of view.
Visited places are identified by matching place names in the generated captions to a predefined set of place types.
An example of the stored memory and further construction details are provided in the supplementary material.

\subsection{Query-aware reasoning}
\label{sec:plan}
Different questions require different evidence from the accumulated memory.
For example, determining where a previously observed object lies relative to the user requires its stored 3D position and the current camera pose, whereas recalling a past interaction requires visual observations from that moment.
\method\ therefore follows a \emph{plan--retrieve--answer} procedure.
The planner determines which evidence sources are needed without accessing the video.
The retrieval stage gathers the required visual and spatial information, and a frozen MLLM generates an answer from the assembled context under the answering-input budget $B$.

\definecolor{groupGray}{HTML}{F3F6F8}
\definecolor{oursBlue}{HTML}{DCEBFA}
\definecolor{lightyellow}{RGB}{255, 250, 194}
\definecolor{lightgreen}{RGB}{176, 230, 130}
\definecolor{lightorange}{RGB}{252, 196, 140}
\begin{table*}[t]
\centering
\caption{\textbf{Results on UCS-Bench~\cite{ucsbench}.} Multiple-choice accuracy (\%) across four categories of user-centric spatial reasoning. \# Frames denotes the number of input frames or the processing frame rate for streaming models. \# Tokens is the average multimodal input to the final answering MLLM, and Time (s) is the average complete-response latency measured on one H200 GPU, both over a fixed pool of 1,199 questions. Bold indicates the best result within the 12k-token answering-input budget. $^{*}$ Reimplemented by adding the method's memory to the same 32 uniformly sampled frames. $^{\dagger}$ Not in the original paper, run by us. $^{\ddagger}$ Reproduced with the official DirectMe code (Qwen3-VL-8B). The Qwen3.5-9B row replaces only its answering MLLM.}
\label{tab:ucs_main}
\vspace{-4pt}
\footnotesize
\setlength{\tabcolsep}{2pt}
\renewcommand{\arraystretch}{0.9}
\setlength{\fboxsep}{1pt}
\begin{adjustbox}{max width=\textwidth}
\begin{tabular}{l@{\hskip 0.5pt}c c | c c c | c c c | c c c | c c c | c c c}
\toprule
\multirow{2}{*}{\textbf{Model}} & \multirow{2}{*}{\textbf{Size}} & \multirow{2}{*}{\textbf{\# Frames}} & \multicolumn{3}{c|}{\textbf{Trajectory \& Movement}} & \multicolumn{3}{c|}{\textbf{Position \& Orientation}} & \multicolumn{3}{c|}{\textbf{Proximity \& Reachability}} & \multicolumn{3}{c|}{\textbf{Category \& Quantity}} & \multirow{2}{*}{\textbf{Overall}} & \multirow{2}{*}{\textbf{\# Tokens}} & \multirow{2}{*}{\textbf{Time (s)}} \\
\cmidrule(lr){4-6}\cmidrule(lr){7-9}\cmidrule(lr){10-12}\cmidrule(lr){13-15}
 &  &  & Overall & My Traj. & Obj. Traj. & Overall & Ego-centric & Relative & Overall & Distance & Reachability & Overall & Obj. Category & Obj. Quantity &  &  \\
\midrule
\rowcolor{groupGray}\multicolumn{18}{l}{\textit{Reference}} \\
Human & - & - & 91.7 & 90.9 & 94.1 & 87.6 & 84.0 & 89.8 & 96.8 & 95.0 & 98.2 & 90.0 & 94.3 & 88.1 & 91.0 & - & - \\
Random & - & - & 19.1 & 20.8 & 14.2 & 22.7 & 24.4 & 21.5 & 49.7 & 51.8 & 48.1 & 19.4 & 20.3 & 19.0 & 25.7 & - & - \\
\midrule
\rowcolor{groupGray}\multicolumn{18}{l}{\textit{Proprietary MLLMs}} \\
GPT-5~\cite{singh2025openai} & - & 50 & 44.5 & 43.3 & 48.1 & 37.8 & 40.2 & 36.3 & 55.4 & 52.9 & 57.5 & 41.4 & 58.8 & 33.5 & 43.7 & - & - \\
Gemini3-Flash~\cite{gemini3flash} & - & 50 & 43.8 & 43.2 & 45.5 & 38.0 & 38.7 & 37.6 & 52.9 & 50.2 & 54.9 & 38.9 & 56.2 & 31.1 & 42.2 & - & - \\
\midrule
\rowcolor{groupGray}\multicolumn{18}{l}{\textit{Open-source MLLMs}} \\
Qwen2.5-VL~\cite{Qwen2.5-VL} & 7B & 64 & 41.6 & 41.0 & 43.1 & 40.8 & 42.8 & 39.5 & 51.3 & 47.4 & 54.3 & 42.5 & 50.1 & 39.2 & 43.4 & 15.0k & 1.12 \\
Qwen3-VL~\cite{bai2025qwen3} & 8B & 64 & 44.6 & 43.1 & 48.7 & 40.1 & 43.6 & 37.9 & 50.9 & 49.2 & 52.1 & 42.9 & 52.8 & 38.4 & 44.0 & 11.8k & 0.91 \\
InternVL3~\cite{zhu2025internvl3} & 8B & 64 & 44.9 & 44.4 & 46.5 & 39.1 & 42.2 & 37.2 & 52.2 & 48.6 & 55.1 & 42.2 & 53.5 & 37.1 & 43.8 & 15.1k & 0.88 \\
InternVL3.5~\cite{wang2025internvl3_5} & 8B & 64 & 44.0 & 42.3 & 48.8 & 39.8 & 40.6 & 39.2 & 52.9 & 49.3 & 55.7 & 39.2 & 47.9 & 35.2 & 42.9 & 15.1k & 0.93 \\
Qwen3.5~\cite{qwen35}$^{\dagger}$ & 9B & 64 & 51.7 & 50.7 & 54.9 & 35.2 & 28.5 & 39.5 & 48.3 & 45.5 & 50.6 & 37.1 & 50.4 & 31.2 & 41.8 & 11.8k & 0.87 \\
\midrule
\rowcolor{groupGray}\multicolumn{18}{l}{\textit{Spatial MLLMs}} \\
Spatial-MLLM~\cite{spatialmllm} & 3B & 64 & 33.2 & 34.1 & 30.6 & 26.1 & 28.6 & 24.4 & 53.6 & 46.0 & 59.5 & 30.9 & 36.3 & 28.5 & 34.3 & 8.4k & 3.23 \\
SenseNova-SI~\cite{cai2026scaling} & 8B & 64 & 38.2 & 38.7 & 36.3 & 30.8 & 32.0 & 30.0 & 49.0 & 47.2 & 50.3 & 37.0 & 45.5 & 33.3 & 37.8 & 15.1k & 0.88 \\
Cambrian-S~\cite{cambrians} & 7B & 64 & 44.2 & 44.0 & 44.5 & 35.9 & 36.2 & 35.7 & 52.3 & 43.7 & 59.0 & 40.8 & 50.4 & 36.6 & 42.4 & 3.8k & 1.17 \\
\midrule
\rowcolor{groupGray}\multicolumn{18}{l}{\textit{Streaming MLLMs}} \\
Flash-VStream~\cite{flashvstreamrt} & 7B & 1fps & 26.1 & 27.3 & 22.1 & 23.0 & 23.7 & 22.5 & 48.8 & 44.4 & 52.2 & 23.4 & 27.2 & 21.8 & 28.5 & 6.5k & 0.35 \\
Dispider~\cite{dispider} & 7B & 1fps & 40.2 & 40.6 & 38.7 & 29.1 & 30.1 & 28.4 & 51.6 & 44.9 & 53.5 & \textbf{40.2} & 38.7 & 29.4 & 36.7 & 4.3k & 1.40 \\
VideoChat-Online~\cite{huang2025onlinevideounderstandingovbench} & 4B & 1fps & 35.7 & 36.3 & 33.7 & 30.3 & 32.2 & 29.0 & 51.9 & 45.7 & 56.8 & 36.4 & 43.1 & 33.5 & 37.5 & 1.4k & 1.58 \\
\midrule
\rowcolor{groupGray}\multicolumn{18}{l}{\textit{Streaming spatial MLLMs}} \\
Stream3D-VLM~\cite{stream3dvlm}$^{\dagger}$ & 4B & 32 & 32.1 & 32.6 & 30.7 & 30.9 & 30.6 & 31.1 & 46.3 & 44.7 & 47.6 & 33.0 & 38.9 & 30.4 & 34.7 & 7.8k & 2.79 \\
\midrule
\rowcolor{groupGray}\multicolumn{18}{l}{\textit{Spatial memory-based methods}} \\
DirectMe~\cite{ucsbench} (Qwen3-VL)$^{\ddagger}$ & 8B & $\le$32 & 36.7 & 34.9 & 42.3 & 34.2 & 33.5 & 34.7 & 47.3 & 44.6 & 49.5 & 32.6 & 39.3 & 29.6 & 36.5 & 5.4k & 0.77 \\
DirectMe~\cite{ucsbench} (Qwen3.5-9B)$^{\ddagger}$ & 9B & $\le$32 & 44.3 & 43.1 & 47.8 & 32.4 & 29.7 & 34.1 & 47.7 & 45.3 & 49.6 & 32.1 & 42.6 & 27.4 & 37.6 & 5.5k & 0.76 \\
Qwen3.5-9B-online & 9B & 32 & 50.1 & 48.8 & 54.2 & 34.8 & 29.8 & 38.1 & 48.3 & 44.9 & 50.9 & 37.0 & 50.5 & 31.0 & 41.3 & 6.3k & 0.47 \\
+ DAAAM~\cite{daaam}$^{*}$ & 9B & 32 & 49.0 & 47.1 & 54.7 & 37.9 & 33.6 & 40.6 & 48.8 & 46.0 & 51.0 & 35.8 & 51.1 & 29.1 & 41.5 & 12.8k & 0.62 \\
+ ReMEmbR~\cite{remembr}$^{*}$ & 9B & 32 & 48.7 & 47.9 & 50.8 & 36.6 & 32.0 & 39.6 & 48.9 & 45.5 & 51.7 & 36.9 & 49.7 & 31.3 & 41.5 & 9.8k & 12.08 \\
\rowcolor{oursBlue}\textbf{+ \method\ (ours)} & 9B & $\le$32 & \textbf{53.7} & \textbf{51.9} & \textbf{59.3} & \textbf{43.8} & \textbf{42.6} & \textbf{44.7} & \textbf{55.7} & \textbf{52.3} & \textbf{58.4} & \textbf{40.2} & \textbf{53.7} & \textbf{34.2} & \textbf{46.8} & 7.1k & 1.25 \\
\bottomrule
\end{tabular}
\end{adjustbox}
\end{table*}
\paragraph{Plan.}
Given a question $q$ at time $t_q$, a frozen MLLM generates an evidence plan $\pi = \{\texttt{target}, \texttt{when}, \texttt{objects}, \texttt{use}\}$.
The \texttt{target} field specifies what must be determined to answer the question, while \texttt{when} identifies the temporal scope of the required evidence.
The \texttt{objects} field lists the objects involved in the question.
Based on these fields, \texttt{use} selects up to four sources from three temporal evidence sources (\texttt{recent}, \texttt{spread}, \texttt{search}) and seven spatial memory readouts (\texttt{objects}, \texttt{boxes}, \texttt{motion}, \texttt{depth}, \texttt{places}, \texttt{revisit}, \texttt{map}). The resulting plan guides evidence retrieval and answer generation.

\definecolor{groupGray}{HTML}{F3F6F8}
\definecolor{oursBlue}{HTML}{DCEBFA}
\definecolor{lightyellow}{RGB}{255, 250, 194}
\definecolor{lightgreen}{RGB}{176, 230, 130}
\definecolor{lightorange}{RGB}{252, 196, 140}
\begin{table*}[t]
\centering
\caption{\textbf{Results on OVO-S-Bench~\cite{ovosbench}.} Multiple-choice accuracy (\%) across four levels of streaming spatial reasoning, averaged over the 12 subtasks. \# Frames, \# Tokens, and Time (s) follow the definitions in \cref{tab:ucs_main}. For DirectMe, 90 questions unsupported by its official code are answered with 32 uniformly sampled frames using the same MLLM. Bold indicates the best result within the 12k-token answering-input budget. $^{*}$ Reimplemented by adding the method's memory to the same 32 uniformly sampled frames. $^{\dagger}$ Not in the original paper, run by us. $^{\ddagger}$ Reproduced with the official DirectMe code (Qwen3-VL-8B). The Qwen3.5-9B row replaces only its answering MLLM.}
\label{tab:ovo_main}
\vspace{-4pt}
\footnotesize
\setlength{\tabcolsep}{2pt}
\renewcommand{\arraystretch}{0.9}
\setlength{\fboxsep}{1pt}
\begin{adjustbox}{max width=\textwidth}
\begin{tabular}{l@{\hskip 0.5pt}c c | c c c c | c c c c | c c c c | c c c c | c c c}
\toprule
\multirow{2}{*}{\textbf{Model}} & \multirow{2}{*}{\textbf{Size}} & \multirow{2}{*}{\textbf{\# Frames}} & \multicolumn{4}{c|}{\textbf{L1: Instant.\ Ego.\ Perc.}} & \multicolumn{4}{c|}{\textbf{L2: Context Tracking}} & \multicolumn{4}{c|}{\textbf{L3: Gen.\ Spatial Reas.}} & \multicolumn{4}{c|}{\textbf{L4: Alloc.\ Spatial Map.}} & \multirow{2}{*}{\textbf{Avg.}} & \multirow{2}{*}{\textbf{\# Tokens}} & \multirow{2}{*}{\textbf{Time (s)}} \\
\cmidrule(lr){4-7}\cmidrule(lr){8-11}\cmidrule(lr){12-15}\cmidrule(lr){16-19}
 &  &  & 1.1 & 1.2 & 1.3 & Avg. & 2.1 & 2.2 & 2.3 & Avg. & 3.1 & 3.2 & 3.3 & Avg. & 4.1 & 4.2 & 4.3 & Avg. &  &  \\
\midrule
\rowcolor{groupGray}\multicolumn{22}{l}{\textit{Reference}} \\
Random Baseline & -- & - & 33.93 & 25.49 & 30.00 & 29.81 & 37.44 & 26.77 & 41.08 & 35.10 & 50.00 & 25.00 & 25.00 & 33.33 & 25.00 & 31.25 & 25.00 & 27.08 & 31.33 & - & - \\
Human (streaming) & -- & - & 91.77 & 95.85 & 92.02 & 93.21 & 86.87 & 77.98 & 78.23 & 81.03 & 88.67 & 87.30 & 83.33 & 86.43 & 79.21 & 86.67 & 71.70 & 79.19 & 84.97 & - & - \\
\midrule
\rowcolor{groupGray}\multicolumn{22}{l}{\textit{Proprietary MLLMs}} \\
GPT-5.4~\cite{openai2026gpt54} & -- & 128 & 52.08 & 63.70 & 48.13 & 54.64 & 46.25 & 57.92 & 68.61 & 57.59 & 61.33 & 36.51 & 54.55 & 50.80 & 32.67 & 62.50 & 26.42 & 40.53 & 50.89 & - & - \\
Gemini-3.1-Pro~\cite{google2026gemini31pro} & -- & 128 & 58.69 & 71.18 & 55.89 & 61.92 & 57.92 & 59.97 & 74.23 & 64.04 & 67.33 & 41.27 & 59.09 & 55.90 & 60.40 & 81.67 & 22.64 & 54.90 & 59.19 & - & - \\
Gemini-3.1-Flash-Lite~\cite{google2026gemini31flashlite} & -- & 128 & 51.19 & 63.38 & 47.70 & 54.09 & 47.98 & 47.61 & 60.98 & 52.19 & 58.67 & 49.21 & 54.55 & 54.14 & 35.64 & 68.33 & 24.53 & 42.83 & 50.81 & - & - \\
\midrule
\rowcolor{groupGray}\multicolumn{22}{l}{\textit{Open-source MLLMs}} \\
Qwen2.5-VL~\cite{Qwen2.5-VL} & 7B & 128 & 42.89 & 40.26 & 38.87 & 40.67 & 40.24 & 36.31 & 59.98 & 45.51 & 54.67 & 23.81 & 59.09 & 45.86 & 47.52 & 65.83 & 20.75 & 44.70 & 44.19 & 25.3k & 2.10 \\
Qwen3-VL~\cite{bai2025qwen3} & 4B & 128 & 32.91 & 53.19 & 43.65 & 43.25 & 47.26 & 34.25 & 63.04 & 48.18 & 57.33 & 38.10 & 68.18 & 54.54 & 25.74 & 70.00 & 28.30 & 41.35 & 46.83 & 20.0k & 1.26 \\
Qwen3.5~\cite{qwen35} & 9B & 128 & 43.25 & 55.03 & 44.13 & 47.47 & 44.52 & 38.53 & 65.05 & 49.37 & 56.67 & 33.33 & 60.60 & 50.20 & 25.74 & 63.33 & 20.75 & 36.61 & 45.91 & 20.0k & 1.39 \\
InternVL-3.5~\cite{wang2025internvl3_5} & 8B & 128 & 47.86 & 54.60 & 35.31 & 45.92 & 40.95 & 40.31 & 56.22 & 45.83 & 54.00 & 26.98 & 60.61 & 47.20 & 34.65 & 55.00 & 28.30 & 39.32 & 44.57 & 32.2k & 2.30 \\
\midrule
\rowcolor{groupGray}\multicolumn{22}{l}{\textit{Spatial MLLMs}} \\
Spatial-MLLM~\cite{spatialmllm} & 7B & 128 & 34.39 & 34.35 & 38.41 & 35.72 & 40.00 & 29.03 & 48.53 & 39.19 & 54.00 & 17.46 & 31.82 & 34.43 & 23.76 & 55.00 & 30.19 & 36.32 & 36.41 & 13.1k & 6.38 \\
Cambrian-S~\cite{cambrians} & 7B & 128 & 42.79 & 43.75 & 34.14 & 40.23 & 38.57 & 32.00 & 49.53 & 40.03 & 54.00 & 15.87 & 40.91 & 36.93 & 18.81 & 50.00 & 20.75 & 29.85 & 36.76 & 5.4k & 2.35 \\
VST-7B-SFT~\cite{vst} & 7B & 128 & 48.70 & 42.92 & 38.11 & 43.24 & 41.85 & 28.69 & 61.41 & 43.98 & 50.67 & 26.98 & 53.03 & 43.56 & 24.75 & 62.50 & 26.42 & 37.89 & 42.17 & 13.2k & 1.18 \\
SenseNova-SI-1.5~\cite{cai2026scaling} & 8B & 128 & 43.99 & 44.67 & 37.74 & 42.13 & 45.83 & 27.69 & 53.66 & 42.39 & 54.00 & 31.75 & 42.42 & 42.72 & 21.78 & 42.50 & 33.96 & 32.75 & 40.00 & 32.3k & 2.09 \\
\midrule
\rowcolor{groupGray}\multicolumn{22}{l}{\textit{Streaming MLLMs}} \\
Flash-VStream~\cite{flashvstreamrt} & 7B & 2fps & 15.26 & 22.70 & 17.99 & 18.65 & 31.85 & 21.61 & 36.34 & 29.93 & 35.33 & 9.52 & 22.73 & 22.53 & 14.85 & 54.17 & 16.98 & 28.67 & 24.94 & 6.4k & 0.34 \\
StreamForest~\cite{odvbench2025} & 7B & 1fps & 47.69 & 56.74 & 35.48 & 46.64 & 42.74 & 36.64 & 56.22 & 45.20 & \textbf{60.00} & 30.16 & 59.09 & 49.75 & 26.73 & 59.17 & 18.87 & 34.92 & 44.13 & 5.9k & 0.76 \\
StreamingVLM~\cite{streamingvlm} & 7B & 2fps & 40.29 & 41.43 & 34.25 & 38.66 & \textbf{47.74} & 39.72 & \textbf{64.11} & \textbf{50.52} & 46.67 & 28.57 & 50.00 & 41.75 & 38.61 & 64.17 & 20.75 & 41.18 & 43.03 & 11.6k & 1.78 \\
HERMES~\cite{hermes} & 7B & 2fps & 42.00 & 46.35 & 34.29 & 40.88 & 40.48 & 36.92 & 58.85 & 45.42 & 56.00 & 30.16 & 62.12 & 49.43 & 41.58 & \textbf{70.00} & 16.98 & 42.85 & 44.64 & 5.2k & 0.05 \\
FluxMem~\cite{xie2026fluxmem} & 7B & 1fps & 41.46 & 44.58 & 42.89 & 42.98 & 43.33 & 39.36 & 59.98 & 47.56 & 53.33 & 28.57 & 54.55 & 45.48 & \textbf{48.51} & 64.17 & 15.09 & 42.59 & 44.65 & 6.6k & 2.65 \\
\midrule
\rowcolor{groupGray}\multicolumn{22}{l}{\textit{Streaming spatial MLLMs}} \\
Stream3D-VLM~\cite{stream3dvlm}$^{\dagger}$ & 4B & 32 & 39.01 & 44.90 & 30.02 & 37.98 & 44.29 & \textbf{47.17} & 54.29 & 48.58 & 56.67 & 15.87 & 42.42 & 38.32 & 30.53 & 36.67 & 30.19 & 32.46 & 39.34 & 6.6k & 2.30 \\
\midrule
\rowcolor{groupGray}\multicolumn{22}{l}{\textit{Spatial memory-based methods}} \\
DirectMe~\cite{ucsbench} (Qwen3-VL)$^{\ddagger}$ & 8B & $\le$32 & 31.03 & 40.78 & 27.84 & 33.22 & 42.50 & 21.44 & 47.22 & 37.06 & 59.33 & 20.63 & 46.97 & 42.31 & 25.19 & 50.00 & 26.42 & 33.87 & 36.61 & 3.1k & 0.50 \\
DirectMe~\cite{ucsbench} (Qwen3.5-9B)$^{\ddagger}$ & 9B & $\le$32 & 40.26 & 39.72 & 41.28 & 40.42 & 39.40 & 28.83 & 47.79 & 38.68 & 55.33 & 23.81 & 46.97 & 42.04 & 29.77 & 48.89 & 20.75 & 33.14 & 38.57 & 3.2k & 0.48 \\
Qwen3.5-9B-online & 9B & 32 & 51.11 & 60.57 & 45.19 & 52.29 & 46.25 & 38.50 & 59.54 & 48.10 & 56.67 & 30.16 & 54.55 & 47.12 & 29.77 & 58.89 & 20.75 & 36.47 & 46.00 & 5.2k & 0.35 \\
+ DAAAM~\cite{daaam}$^{*}$ & 9B & 32 & 52.43 & 57.05 & 37.85 & 49.11 & 43.63 & 38.17 & 57.41 & 46.40 & 52.00 & 42.86 & 59.09 & 51.32 & 25.19 & 57.78 & 28.30 & 37.09 & 45.98 & 11.3k & 0.54 \\
+ ReMEmbR~\cite{remembr}$^{*}$ & 9B & 32 & 50.21 & 56.57 & 45.80 & 50.86 & 46.19 & 46.25 & 58.66 & 50.37 & 56.67 & 41.27 & 51.52 & 49.82 & 32.06 & 60.00 & 22.64 & 38.23 & 47.32 & 8.1k & 9.64 \\
\rowcolor{oursBlue}\textbf{+ \method\ (ours)} & 9B & $\le$32 & \textbf{55.12} & \textbf{74.20} & \textbf{60.47} & \textbf{63.26} & 45.42 & 46.69 & 57.79 & 49.97 & 55.33 & \textbf{44.44} & \textbf{66.67} & \textbf{55.48} & 43.51 & 61.11 & \textbf{35.85} & \textbf{46.82} & \textbf{53.88} & 3.8k & 0.98 \\
\bottomrule
\end{tabular}
\end{adjustbox}
\end{table*}
\paragraph{Retrieve.}
\label{sec:assembly}
The retrieval stage collects the evidence requested in \texttt{use} along two paths, temporal retrieval for the frame sources and spatial readout for the others.

\textit{Temporal evidence retrieval.}
This path identifies relevant time windows and retrieves their frames and captions.
If \texttt{recent} is the only temporal evidence source, \method\ uses the four-second window ending at $t_q$ and samples its four most recent frames.
Otherwise, \texttt{spread} and \texttt{search} share a two-stage retrieval procedure despite representing different intents in the plan.
First, each observed second $t \le t_q$ is scored by the similarity between the question with its options and the stored frame and caption embeddings.
The two similarity scores are standardized over the observed history and averaged.
The highest-scoring timestamps are used to construct candidate windows. 
A window immediately preceding $t_q$ is also included.
Second, embedding similarity may retrieve visually similar but irrelevant moments. A frozen MLLM therefore examines one frame and its caption from each candidate window and selects up to three relevant windows based on the question, its options, and the planning target.
\method\ then samples at most 32 frames at 1\,fps from the selected windows and retrieves their corresponding captions.

\textit{Spatial memory readout.}
\method\ retrieves spatial information from memory and renders it as text descriptions or bird's-eye-view maps.
The \texttt{objects} readout retrieves relevant object records, including their stays and location changes.
Using the camera pose at $t_q$, it computes user-centric directions and distances from stored object positions, even for objects no longer in view.
The \texttt{boxes} and \texttt{depth} readouts provide object detections in the retrieved frames and distances to objects in the current view, respectively.
The \texttt{motion} readout describes recent camera movement, while \texttt{places} and \texttt{revisit} provide the visited-place timeline and earlier times at nearby positions with similar headings.
Finally, \texttt{map} renders the camera trajectory, visited places, and relevant objects in a bird's-eye view.

\paragraph{Answer.}
The retrieved frames, their captions, and spatial memory readouts are assembled into a multimodal context for the frozen answering MLLM.
If the estimated input exceeds the answering-input budget $B$, \method\ reduces the number of sampled frames while retaining the selected evidence windows.
The MLLM then generates an answer without further retrieval.
Complete-response latency includes planning, retrieval, spatial readout rendering, and answer generation.
Additional implementation details and prompts are provided in the supplementary material.

\section{Experiments}
\label{sec:experiments}

\subsection{Benchmarks and Metrics}
\label{sec:setup}
We evaluate \method on two streaming spatial video QA benchmarks, UCS-Bench~\cite{ucsbench} and OVO-S-Bench~\cite{ovosbench}. 
Both require answering questions using only the video observed up to the query time $t_q$.

\noindent\textbf{UCS-Bench}~\cite{ucsbench} contains 8,114 user-centric questions from 532 long first-person videos. Questions are organized into four categories, each with two subtypes: \emph{trajectory \& movement}, \emph{position \& orientation}, \emph{proximity \& reachability} and \emph{category \& quantity}.

\noindent\textbf{OVO-S-Bench}~\cite{ovosbench} contains 1,722 queries from 339 videos, ranging from indoor walkthroughs to driving. 
It evaluates four levels of spatial understanding: L1, perception of the current view; L2, tracking information that has left the view; L3, spatial reasoning such as change verification and route planning; and L4, allocentric mapping of the explored space.

\noindent\textbf{Evaluation metrics.}
We report accuracy, average answering-input tokens, and complete-response latency. Accuracy is computed over all questions for UCS-Bench and as the mean over the 12 subtasks for OVO-S-Bench, following the original papers. Answering-input tokens measure the multimodal input to the final answering MLLM, excluding planning and retrieval calls. Complete-response latency is measured from query arrival to the final answer token, including planning, retrieval, spatial readout rendering, and answer generation. We measure answering-input tokens and complete-response latency over a fixed pool of 1,199 questions (800 from UCS-Bench and 399 from OVO-S-Bench) that covers every category and the range of query times, on one H200 GPU with batch size 1. For every method, the frames and any memory up to $t_q$ are already available when the question arrives.

\subsection{Implementation Details}
\label{sec:impl}
\noindent\textbf{Backbone and baselines.}
All query-time MLLM calls in \method\ use the same frozen Qwen3.5-9B~\cite{qwen35} with greedy decoding and without thinking mode. 
The answering stage uses each benchmark's multiple-choice prompt.
Following the bounded-input setting of Flash-VStream~\cite{flashvstreamrt}, we set the answering-input budget to $B{=}12{,}000$ tokens per query.
Frames are resized to 512 pixels on the longer side.
At this resolution, 32 uniformly sampled frames stay within the budget for every question (at most 8.5k tokens), while 64 frames can exceed it (up to 16.7k tokens on UCS-Bench).
We therefore use the same MLLM with 32 frames uniformly sampled from $[0, t_q]$ as our main baseline (Qwen3.5-9B-online).
We also reimplement DAAAM~\cite{daaam} and ReMEmbR~\cite{remembr} on the same backbone, adding their structured memories to the same 32 frames.
Stream3D-VLM~\cite{stream3dvlm} is evaluated with 32 uniform frames, while DirectMe~\cite{ucsbench} uses its released implementation with Qwen3-VL-8B~\cite{bai2025qwen3} and, with the same memory and retrieved keyframes, with Qwen3.5-9B as the answering MLLM.
Other rows follow the original papers, and we measure their tokens and latency under the same settings.

\noindent\textbf{Memory construction.}
The modules run in parallel on one GPU over the incoming stream.
DA3-Nested-Giant-Large-1.1~\cite{da3} processes 2\,fps frames with a sliding window of 8 frames and a stride of 2.
\mbox{YOLOE-26x-seg}~\cite{yoloe,yolo26} detects objects on every 2\,fps frame with a fixed vocabulary of 715 object phrases, and CLIP ViT-B/32~\cite{clip} encodes the detected crops.
Qwen3.5-2B~\cite{qwen35} generates one caption per second, and Qwen3-VL-Embedding-2B~\cite{qwen3vlemb} embeds the frame and caption of every second.

\noindent\textbf{Query-time reasoning.}
The planner writes at most 200 tokens.
Candidate windows of $\pm 5$\,s cover at most 60\,s, the MLLM selects up to three of them, and at most 32 frames are taken from them at 1\,fps.
Additional implementation details are provided in the supplementary material.

\subsection{Results}
\label{sec:results}
\paragraph{Results on UCS-Bench.}
\Cref{tab:ucs_main} compares \method\ with general-purpose MLLMs, spatial MLLMs, streaming MLLMs, streaming spatial MLLMs, and spatial memory-based methods.
With the same frozen Qwen3.5-9B backbone, increasing uniform sampling from 32 to 64 frames improves accuracy only marginally, from 41.3\% to 41.8\%.
In contrast, \method\ achieves 46.8\% accuracy with 7.1k answering-input tokens on average, compared with 11.8k for 64-frame uniform sampling.
\method\ also outperforms spatial MLLMs (34.3\%--42.4\%) and streaming MLLMs (28.5\%--37.5\%) under their respective evaluation settings.
Among streaming spatial MLLMs, Stream3D-VLM and DirectMe achieve 34.7\% and 36.5\%, respectively.
Under the same Qwen3.5-9B backbone, DirectMe reaches 37.6\%, while DAAAM and ReMEmbR each achieve 41.5\%.
The largest gain over uniform sampling occurs in position and orientation (34.8\% to 43.8\%), particularly egocentric position questions ($+$12.8 points).

\paragraph{Results on OVO-S-Bench.}
\Cref{tab:ovo_main} compares the same method categories across four levels of spatial reasoning.
\method\ improves accuracy from 46.00\% with 32 uniform frames to 53.88\%, using 3.8k answering-input tokens on average.
Increasing uniform sampling to 128 frames yields only 45.91\% accuracy with 20.0k tokens.
\method\ also exceeds spatial MLLMs (36.41\%--42.17\%) and streaming MLLMs (24.94\%--44.65\%).
Among streaming spatial MLLMs, Stream3D-VLM achieves 39.34\%, while DirectMe reaches 36.61\% with its released implementation.
With the same Qwen3.5-9B backbone, DirectMe, DAAAM, and ReMEmbR achieve 38.57\%, 45.98\%, and 47.32\%, respectively.
The largest gains over uniform sampling occur in L1 perception (52.29\% to 63.26\%) and L4 allocentric mapping (36.47\% to 46.82\%).

\definecolor{ucsC}{HTML}{DCE8FB}\definecolor{ovoC}{HTML}{FCE6D4}
\begin{table*}[!t]
  \centering
  \begin{minipage}[t]{\columnwidth}
  \centering
  \small
  \captionof{table}{\textbf{Complementarity of Temporal Retrieval and Spatial Memory.} Accuracy (\%) across different frame selection settings, with and without spatial memory. Gray rows use the benchmark-default frame budgets and may exceed the 12k-token answering-input budget. Oracle samples annotated evidence intervals at 1\,fps, up to the default frame budget. The remaining rows are evaluated under the 12k-token answering-input budget.}
  \label{tab:ablation}
  \setlength{\tabcolsep}{4pt}
  \begin{adjustbox}{totalheight=78pt}
  \begin{tabular}{@{}lc|cc|cc@{}}
    \toprule
    \multirow{2}{*}{Setting} & \multirow{2}{*}{\# Frames} & \multicolumn{2}{c|}{\cellcolor{ucsC}UCS-Bench} & \multicolumn{2}{c}{\cellcolor{ovoC}OVO-S-Bench} \\
    \cmidrule(lr){3-4}\cmidrule(l){5-6}
     &  & w/o memory & w/ memory & w/o memory & w/ memory \\
    \midrule
    \textcolor{gray}{Oracle} & \textcolor{gray}{$\le$64\,/\,$\le$128} & \textcolor{gray}{48.6} & \textcolor{gray}{50.7} & \textcolor{gray}{51.66} & \textcolor{gray}{55.13} \\
    \textcolor{gray}{Uniform} & \textcolor{gray}{64\,/\,128} & \textcolor{gray}{41.8} & \textcolor{gray}{--} & \textcolor{gray}{46.42} & \textcolor{gray}{--} \\
    \midrule
    None & 0 & -- & 43.1 & -- & 46.68 \\
    Recent & 4 & 40.7 & 43.7 & 44.78 & 49.15 \\   %
    Uniform & 32 & 41.3 & 44.5 & 46.00 & 49.05 \\
    \rowcolor{oursBlue}Retrieved & $\le$32 & 45.1 & \textbf{46.8} & 47.35 & \textbf{53.88} \\
    \bottomrule
  \end{tabular}
  \end{adjustbox}
  \end{minipage}\hfill
  \begin{minipage}[t]{\columnwidth}
  \centering
  \small
  \captionof{table}{\textbf{Temporal Evidence Coverage.} Percentage of questions for which a span of consecutive input frames overlaps annotated evidence with temporal IoU $\geq 0.3$. Clue age is defined as $t_q-t_c$, where $t_c$ is the end of the annotated evidence interval. Map-only questions and questions without valid evidence annotations are excluded.}
  \label{tab:evret}
  \setlength{\tabcolsep}{3.5pt}
  \begin{adjustbox}{max width=\linewidth}
  \begin{tabular}{@{}llrcccc@{}}
    \toprule
     & Clue time & \#Q & Recent 4 & Uniform 32 & DirectMe & \method \\
    \midrule
    \multirow{3}{*}{UCS} & $t_q{-}t_c \le 4$\,s & 2,398 & 38.7 & 22.1 & 15.5 & \textbf{41.7} \\
     & $t_q{-}t_c > 4$\,s & 5,709 & 0.0 & 8.1 & 8.0 & \textbf{20.3} \\
     & All & 8,107 & 11.4 & 12.3 & 10.2 & \textbf{26.6} \\
    \midrule
    \multirow{3}{*}{OVO-S} & $t_q{-}t_c \le 4$\,s & 1,181 & \textbf{72.5} & 60.8 & 7.4 & 55.7 \\
     & $t_q{-}t_c > 4$\,s & 239 & 0.0 & 7.9 & 3.3 & \textbf{25.9} \\
     & All & 1,420 & \textbf{60.3} & 51.9 & 6.7 & 50.7 \\
    \bottomrule
  \end{tabular}
  \end{adjustbox}
  \end{minipage}

  \par\vspace{6pt}
  \begin{minipage}[t]{\textwidth}
  \centering\small
  \captionof{table}{\textbf{Spatial Memory Gains by Question Category.} Accuracy gains (percentage points) from adding spatial memory while keeping retrieved frames fixed. For map-only questions, the variant without memory replaces the map with frames retrieved for the same question.}
  \label{tab:memgain}
  \setlength{\tabcolsep}{4pt}
  \begin{adjustbox}{max width=\linewidth}
  \begin{tabular}{@{}lccccccccc|lccccc@{}}
    \toprule
    \cellcolor{ucsC}UCS-Bench & My traj. & Obj.\ traj. & Ego-centric & Relative & Distance & Reach. & Category & Quantity & All & \cellcolor{ovoC}OVO-S-Bench & L1 Instant. & L2 Context & L3 Reason. & L4 Map & All \\
    \midrule
    $\Delta$ & +1.4 & +2.1 & +5.5 & +0.1 & +3.0 & +1.8 & +1.6 & +1.0 & +1.7 & $\Delta$ & +1.4 & +0.5 & +9.1 & +15.1 & +6.5 \\
    \bottomrule
  \end{tabular}
  \end{adjustbox}
  \end{minipage}
  \par\vspace{6pt}
  \begin{minipage}[t]{\columnwidth}
  \centering\small
  \captionof{table}{\textbf{Sensitivity to the Answering-Input Budget.} Accuracy, average answering-input tokens, and complete-response latency under different budgets $B$. Evidence plans and selected windows are fixed across budgets, and at least four frames are kept per question. Tokens and latency are averaged over 1,199 questions.}
  \label{tab:budget}
  \setlength{\tabcolsep}{3.5pt}
  \begin{adjustbox}{totalheight=77pt}
  \begin{tabular}{@{}l|ccc|ccc@{}}
    \toprule
     & \multicolumn{3}{c|}{\cellcolor{ucsC}UCS-Bench} & \multicolumn{3}{c}{\cellcolor{ovoC}OVO-S-Bench} \\
    $B$ & Acc. & Tokens & Time (s) & Acc. & Tokens & Time (s) \\
    \midrule
    \rowcolor{oursBlue}12k & 46.8 & 7.1k & 1.25 & 53.88 & 3.8k & 0.98 \\
    8k & 46.7 & 6.0k & 1.15 & 53.83 & 3.8k & 0.96 \\
    6k & 47.0 & 4.7k & 1.05 & 54.00 & 3.2k & 0.94 \\
    4k & 47.1 & 3.2k & 0.93 & 53.84 & 2.2k & 0.86 \\
    \bottomrule
  \end{tabular}
  \end{adjustbox}
  \end{minipage}\hfill
  \begin{minipage}[t]{\columnwidth}
  \centering\small
  \captionof{table}{\textbf{Online Memory Construction Cost.} Per-module computation costs measured on one H200 GPU over four video streams totaling 5,608 seconds, processed one at a time. Calls/s denotes module executions per video second, and compute time (s/s) denotes computation seconds per video second.}
  \label{tab:construct}
  \setlength{\tabcolsep}{4pt}
  \begin{adjustbox}{max width=\linewidth}
  \begin{tabular}{@{}llcc@{}}
    \toprule
    Module & Model & Calls/s & Compute time (s/s) \\
    \midrule
    Depth \& pose & DA3 & 2 & 0.64 \\
    Detection & YOLOE-26 & 2 & 0.11 \\
    Crop feature & CLIP & 1 & 0.02 \\
    Caption & Qwen3.5-2B & 1 & 0.17 \\
    Embedding & Qwen3-VL-Emb. & 1 & 0.23 \\
    \bottomrule
  \end{tabular}
  \end{adjustbox}
  \end{minipage}
\end{table*}
\paragraph{Accuracy and response time.}
\method\ achieves average complete-response latencies of 1.25\,s on UCS-Bench and 0.98\,s on OVO-S-Bench, compared with 0.47\,s and 0.35\,s for Qwen3.5-9B-online.
These additional costs accompany accuracy improvements of 5.5 and 7.9 percentage points, respectively.
The overhead comes from planning, MLLM-based evidence window selection, and spatial memory readout rendering.
The two MLLM calls each use approximately 0.9k input tokens.
Text readouts take 0.08\,s on average, while map rendering takes 0.8--0.9\,s and becomes more expensive as the number of accumulated spatial points increases.
Questions without map rendering are answered in 1.05\,s and 0.68\,s on average, respectively.
For the longest streams, map rendering can take several seconds.

\subsection{Ablation Study}
\label{sec:ablation}
\begin{figure*}[t]
\centering
\includegraphics[width=\textwidth]{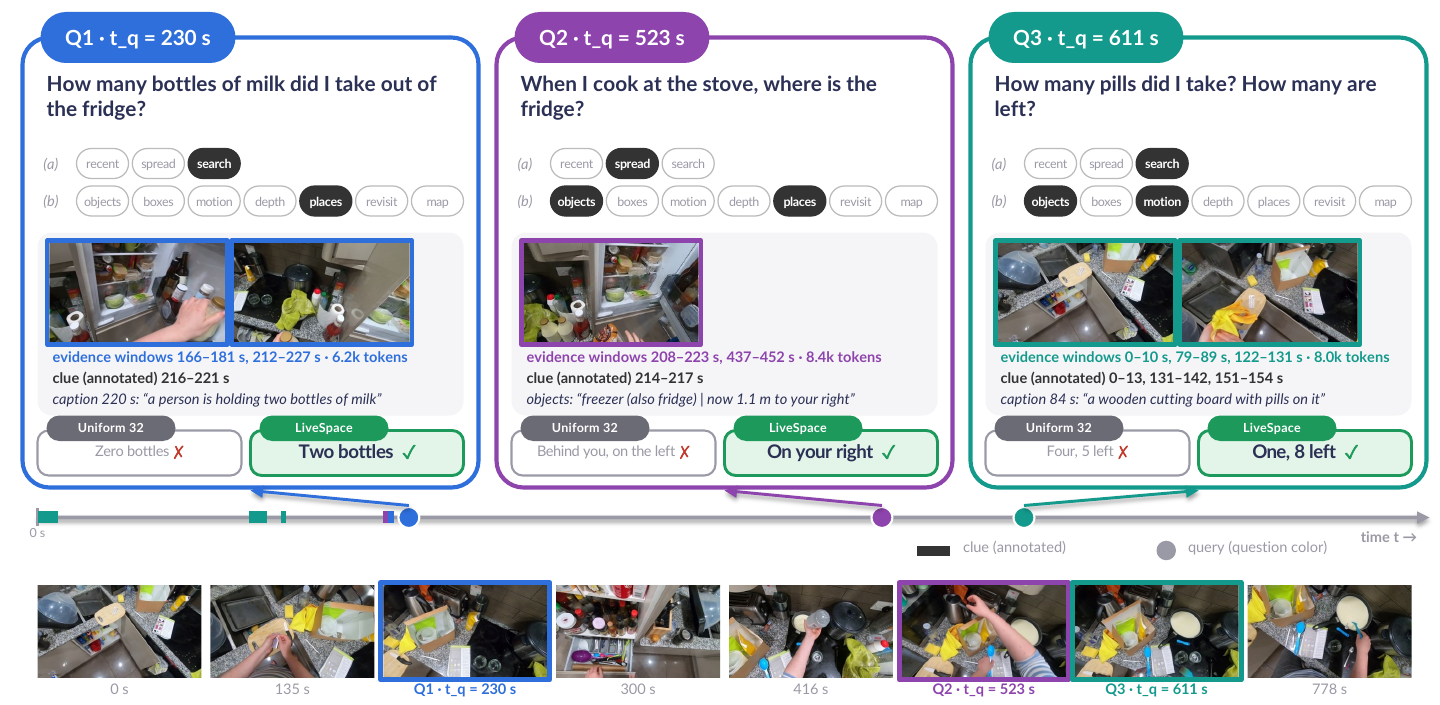}
\caption{\textbf{Qualitative results of \method\ on UCS-Bench.} Three questions from the same kitchen stream illustrate question-aware temporal and spatial evidence retrieval. On the timeline, colored markers indicate query times and the corresponding annotated clues. Each panel shows the evidence windows selected by \method\ and the requested memory sources. \method\ answers all three questions correctly, whereas the 32-frame uniform baseline gives incorrect answers.}
\label{fig:qual3}
\end{figure*}

\paragraph{Temporal retrieval and spatial memory.}
\Cref{tab:ablation} examines temporal evidence selection and spatial memory under two frame-budget settings.
Increasing uniform sampling from 32 to the benchmark-default 64/128 frames yields only marginal gains, from 41.3\% to 41.8\% on UCS-Bench and from 46.00\% to 46.42\% on OVO-S-Bench.
Under the 12k-token answering-input budget, replacing 32 uniform frames with retrieved evidence improves accuracy to 45.1\% and 47.35\%, respectively.
Adding spatial memory to the same evidence further improves accuracy to 46.8\% and 53.88\%.

We also evaluate an annotation-guided Oracle that samples frames from ground-truth evidence intervals up to the benchmark-default frame budget.
Oracle achieves 48.6\% on UCS-Bench and 51.66\% on OVO-S-Bench without spatial memory.
Adding spatial memory to the same Oracle frames further improves accuracy to 50.7\% and 55.13\%, respectively.
These results indicate that persistent spatial information complements temporal evidence retrieval, even when relevant observation intervals are provided by ground-truth annotations.

\paragraph{Temporal evidence coverage.}
\Cref{tab:evret} measures how well retrieved windows cover annotated evidence intervals.
Coverage is defined by a temporal IoU of at least 0.3 between consecutive input-frame spans and annotated evidence.
For questions whose evidence ends more than four seconds before $t_q$, \method\ achieves 20.3\% coverage on UCS-Bench and 25.9\% on OVO-S-Bench, compared with 8.1\% and 7.9\% for 32 uniform frames.
DirectMe achieves 8.0\% and 3.3\%, respectively.
This shows that query-aware retrieval more frequently identifies relevant past intervals than uniform sampling.
Questions answered using only the map are excluded from this analysis.

\paragraph{Where spatial memory helps.}
\Cref{tab:memgain} reports the gains from spatial memory while keeping the retrieved frames fixed.
The largest improvements occur in egocentric position questions on UCS-Bench ($+$5.5 points) and in L3 spatial reasoning and L4 allocentric mapping on OVO-S-Bench ($+$9.1 and $+$15.1 points).
In contrast, object category, quantity, and current-view perception questions show smaller gains.
This suggests that persistent spatial memory is particularly useful for reasoning about object locations and spatial relationships across viewpoints.

\paragraph{Answering-input budget.}
\Cref{tab:budget} evaluates smaller answering-input budgets while keeping the evidence plans and selected windows fixed.
Reducing $B$ from 12k to 4k maintains comparable accuracy on both benchmarks (46.8\% to 47.1\% on UCS-Bench and 53.88\% to 53.84\% on OVO-S-Bench).
Average answering-input tokens decrease to 3.2k and 2.2k, while complete-response latency decreases to 0.93\,s and 0.86\,s, respectively.

\paragraph{Online memory construction.}
\Cref{tab:construct} reports the construction costs of parallel memory modules measured on one H200 GPU.
Four video streams totaling 5,608 seconds are processed one at a time at their incoming frame rates.
Individual modules require 0.02--0.64 seconds of computation per second of video.
During this evaluation, the memory up to the query time is available 0.56\,s after the question arrives in the median and at most 1.5\,s, without growing delay over the streams.
These results indicate that \method\ can maintain spatial memory at the incoming stream rate.

\subsection{Qualitative Results}
\label{sec:qual}
\Cref{fig:qual3} shows three questions asked at different times in the same UCS-Bench kitchen stream.
For Q1, \method\ retrieves the interval showing two milk bottles being taken from the fridge, while uniform sampling incorrectly answers that no bottles were taken.
For Q2, the planner combines temporal evidence with object and place memory to determine the fridge's direction relative to the user.
For Q3, the planner selects temporal search along with object and motion readouts.
The retrieved windows include observations from the beginning of the stream, where the pills are shown on a cutting board, helping the MLLM determine the number taken and remaining.
\method\ answers all three correctly, whereas the uniform baseline fails.

\section{Conclusion}
\label{sec:conclusion}
We presented \method, a training-free framework for streaming spatial intelligence that combines online spatial memory construction with query-aware reasoning.
By selectively retrieving temporal and spatial evidence, \method\ improves accuracy over uniform frame sampling with the same frozen MLLM under a bounded answering-input budget, while maintaining memory at stream rate with approximately one-second average complete-response latency.
Our analyses further show that temporal evidence retrieval and persistent spatial memory are complementary.

\section*{LLM Usage Statement}
We used ChatGPT to improve the clarity and flow of the manuscript and Claude to assist with minor code revisions.
All AI-assisted content was reviewed and verified by the authors, who take full responsibility for the final manuscript and experimental results.
{
    \small
    \bibliographystyle{ieeenat_fullname}
    \bibliography{main}
}

\clearpage
\maketitlesupplementary

\appendix
\crefname{table}{Table}{Tables}\Crefname{table}{Table}{Tables}
\crefname{figure}{Figure}{Figures}\Crefname{figure}{Figure}{Figures}
\crefname{section}{Section}{Sections}\Crefname{section}{Section}{Sections}
\crefname{appendix}{Section}{Sections}\Crefname{appendix}{Section}{Sections}
\crefname{subappendix}{Section}{Sections}\Crefname{subappendix}{Section}{Sections}
\crefname{subsubappendix}{Section}{Sections}\Crefname{subsubappendix}{Section}{Sections}
\crefname{equation}{Equation}{Equations}\Crefname{equation}{Equation}{Equations}   %
\etocdepthtag.toc{mtappendix}
\etocsettagdepth{mtbody}{none}
\etocsettagdepth{mtappendix}{subsection}
\etocsettocstyle{\noindent\textbf{\large Supplementary Contents}\par\vspace{4pt}}{\vspace{6pt}}
\etocsetstyle{section}{}{\par\addvspace{2pt}\noindent}{\textbf{Section}~\etocnumber\hskip 1em\etocthename.\par}{}
\etocsetstyle{subsection}{}{\par\noindent\hangindent 2.6em\hspace*{1em}}{\etocnumber\hskip 1em\etocthename.\par}{}
\tableofcontents

\section{Additional Related Work}
\label{sec:supp_related}
\suppressfloats[t]   %

\paragraph{Tool-augmented spatial agents.}   %
Tool-augmented spatial agents~\cite{chen2025gca,ropero2026riemind,chen2026spacetools,zhang2026think3d,luo2026pyspatial,marsili2025vadar,cho2026spatialclaw} extend MLLMs with specialized perception and geometry tools through structured tool calls, visual programs, and iterative code execution.
These methods primarily focus on spatial reasoning over given images or videos, often requiring multiple model calls and tool executions at query time.
SpatialClaw~\cite{cho2026spatialclaw}, for example, uniformly samples up to 32 frames and performs iterative code execution with up to 30 agent steps, potentially invoking perception and reconstruction tools.
Such iterative processing can incur substantial query-time costs, making low-latency interaction challenging.
In contrast, \method\ incrementally constructs spatial memory as video arrives and follows a fixed plan--retrieve--answer procedure, generating the final answer in a single call without iterative tool execution or refinement.
We provide a comparison with SpatialClaw in \cref{sec:supp_agents}.

\section{Benchmark Details}
\label{sec:supp_bench}
\begin{figure*}[t]
  \centering
  \includegraphics[width=0.75\textwidth]{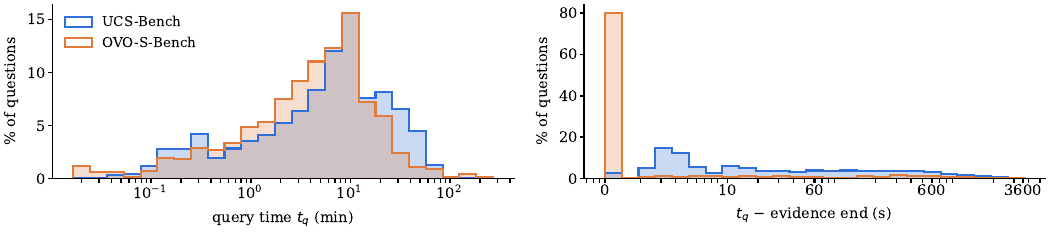}   %
  \caption{\textbf{Temporal Characteristics of the Evaluation Benchmarks.} Distributions of the query time $t_q$ (left) and of the time from the end of the latest annotated evidence interval to $t_q$ (right). The y-axis, \% of questions, is the percentage of each benchmark's questions that fall in each bin, out of all 8,114 UCS-Bench and 1,722 OVO-S-Bench questions on the left and out of the 8,109 and 1,667 questions with annotated evidence on the right.}
  \label{fig:benchstats}
\end{figure*}
We evaluate \method\ on two streaming spatial multiple-choice VideoQA benchmarks, UCS-Bench~\cite{ucsbench} and OVO-S-Bench~\cite{ovosbench}, summarized in \Cref{tab:bench_summary}.
Both require answering questions at a query timestamp $t_q$ using only observations from the video prefix $[0, t_q]$.
The benchmarks cover different spatial reasoning tasks and temporal characteristics, providing complementary evaluation settings for streaming spatial intelligence.

\paragraph{UCS-Bench.}
UCS-Bench~\cite{ucsbench} evaluates user-centric spatial reasoning over long egocentric video streams.
It contains 8,114 questions from 532 videos collected from six sources: EgoLife~\cite{egolife}, HourVideo~\cite{hourvideo}, ScanNet~\cite{scannet}, EPIC-KITCHENS~\cite{damen2020epic}, EgoBlind~\cite{egoblind} and TeleEgo~\cite{teleego}.   %
Questions are organized into four categories with two subtypes each:
(1) \textbf{Trajectory \& Movement}, reasoning about the user's traveled path and object movements (my trajectory, object trajectory),
(2) \textbf{Position \& Orientation}, determining egocentric directions and relative spatial relationships (ego-centric position, relative position \& orientation),
(3) \textbf{Proximity \& Reachability}, comparing distances and judging whether objects are reachable (distance comparison, reachability judgment), and
(4) \textbf{Category \& Quantity}, recalling object categories and tracking changes in object counts (object category recall, quantity change tracking).
Some questions are repeated at different timestamps with updated answers, requiring the model to maintain spatial information as the user moves.

\paragraph{OVO-S-Bench.}
OVO-S-Bench~\cite{ovosbench} evaluates streaming spatial reasoning across four levels, each containing three subtasks.
It includes 1,722 questions, each scored at its query time, from 339 videos collected from nine sources: RoomTour3D~\cite{roomtour3d}, Ego4D~\cite{ego4d}, OmniWorld~\cite{omniworld}, CODa~\cite{coda}, Sekai~\cite{sekai}, Honda HDD~\cite{hondahdd}, ARKitScenes~\cite{arkitscenes}, VSI-Bench~\cite{vsibench} and a YouTube walking tour.\footnote{Counts follow the released question file (1,695 questions expanded to 1,722 by their query times, with labeled and edited versions of a video counted as separate files) and differ from the 1,680 questions over 348 videos reported in~\cite{ovosbench}.}   %
The four levels are
(1) \textbf{L1: Instantaneous Egocentric Perception}, understanding the current view (1.1 egocentric metric perception, 1.2 local spatial relations, 1.3 dynamic spatial perception),
(2) \textbf{L2: Spatiotemporal Context Tracking}, tracking information from previous observations (2.1 scene revisit recognition, 2.2 spatial memory beyond the view, 2.3 chronological spatial memory),
(3) \textbf{L3: Generative Spatial Reasoning}, reasoning about spatial changes, hypothetical situations and navigation (3.1 spatial simulation, 3.2 spatiotemporal consistency verification, 3.3 spatial route planning), and
(4) \textbf{L4: Allocentric Spatial Mapping}, understanding spatial relationships, trajectories and topology across the explored environment (4.1 allocentric direction reasoning, 4.2 topological structure reasoning, 4.3 trajectory--map alignment).

\begin{table}[t]
  \centering
  \footnotesize
  \setlength{\tabcolsep}{2.5pt}   %
  \caption{\textbf{Summary of the Evaluation Benchmarks.} Number of videos, questions and average video length (Len.), and the questions in each category and subtype of UCS-Bench and each level and subtask of OVO-S-Bench. UCS-Bench scores are accuracies over all questions of a group, and OVO-S-Bench level and overall scores are means over the subtask accuracies, following the original papers.}
  \label{tab:bench_summary}
  \begin{tabular}{lrrr}   %
    \toprule
    Benchmark / Category & \#Videos & \#QA & Len.\ (min) \\
    \midrule
    \rowcolor{ucsC}UCS-Bench~\cite{ucsbench} & 532 & 8,114 & 19.9 \\
    \quad Trajectory \& Movement &  & 1,751 &  \\
    \qquad {\scriptsize My trajectory} &  & {\scriptsize 1,314} &  \\
    \qquad {\scriptsize Object trajectory} &  & {\scriptsize 437} &  \\
    \quad Position \& Orientation &  & 2,064 &  \\
    \qquad {\scriptsize Ego-centric position} &  & {\scriptsize 806} &  \\
    \qquad {\scriptsize Relative position \& orientation} &  & {\scriptsize 1,258} &  \\
    \quad Proximity \& Reachability &  & 1,461 &  \\
    \qquad {\scriptsize Distance comparison} &  & {\scriptsize 644} &  \\
    \qquad {\scriptsize Reachability judgment} &  & {\scriptsize 817} &  \\
    \quad Category \& Quantity &  & 2,838 &  \\
    \qquad {\scriptsize Object category recall} &  & {\scriptsize 871} &  \\
    \qquad {\scriptsize Quantity change tracking} &  & {\scriptsize 1,967} &  \\
    \midrule
    \rowcolor{ovoC}OVO-S-Bench~\cite{ovosbench} & 339 & 1,722 & 26.2 \\
    \quad L1 Instantaneous egocentric perception &  & 629 &  \\
    \qquad {\scriptsize 1.1 Egocentric metric perception} &  & {\scriptsize 167} &  \\
    \qquad {\scriptsize 1.2 Local spatial relations} &  & {\scriptsize 194} &  \\
    \qquad {\scriptsize 1.3 Dynamic spatial perception} &  & {\scriptsize 268} &  \\
    \quad L2 Spatiotemporal context tracking &  & 540 &  \\
    \qquad {\scriptsize 2.1 Scene revisit recognition} &  & {\scriptsize 225} &  \\
    \qquad {\scriptsize 2.2 Spatial memory beyond the view} &  & {\scriptsize 168} &  \\
    \qquad {\scriptsize 2.3 Chronological spatial memory} &  & {\scriptsize 147} &  \\
    \quad L3 Generative spatial reasoning &  & 279 &  \\
    \qquad {\scriptsize 3.1 Spatial simulation} &  & {\scriptsize 150} &  \\
    \qquad {\scriptsize 3.2 Spatiotemporal consistency verification} &  & {\scriptsize 63} &  \\
    \qquad {\scriptsize 3.3 Spatial route planning} &  & {\scriptsize 66} &  \\
    \quad L4 Allocentric spatial mapping &  & 274 &  \\
    \qquad {\scriptsize 4.1 Allocentric direction reasoning} &  & {\scriptsize 131} &  \\
    \qquad {\scriptsize 4.2 Topological structure reasoning} &  & {\scriptsize 90} &  \\
    \qquad {\scriptsize 4.3 Trajectory--map alignment} &  & {\scriptsize 53} &  \\
    \bottomrule
  \end{tabular}
\end{table}
\paragraph{Temporal characteristics.}
\Cref{fig:benchstats} compares the query times and clue ages of both benchmarks.
UCS-Bench and OVO-S-Bench have average video lengths of 19.9 and 26.2 minutes, with median query times of 6.9 and 4.8 minutes, respectively.
The latest annotated evidence ends within 5\,s of the query for 38\% of UCS-Bench questions and 84\% of OVO-S-Bench questions.
UCS-Bench therefore places greater emphasis on retrieving earlier observations, while OVO-S-Bench includes more questions grounded in the current or recent view.

\section{Additional Implementation Details}
\label{sec:supp_impl}
\begin{table*}[t]   %
  \centering
  \footnotesize
  \setlength{\tabcolsep}{6pt}
  \caption{\textbf{Configuration of \method.} Memory modules (top) run on the incoming stream, and the reasoning MLLM (bottom) runs when a question arrives. All run on one H200 GPU.}
  \label{tab:config}
  \begin{tabular}{@{}lll@{}}
    \toprule
    Role & Model & Setting \\
    \midrule
    \rowcolor{groupGray}\multicolumn{3}{@{}l}{\textit{Online memory construction} (frames at 2\,fps)} \\
    Depth, poses       & DA3-Nested-Giant-Large-1.1~\cite{da3} & window of 8 frames, stride 2, longer side 504 \\
    Orientation alignment & YOLOE-11L-seg~\cite{yoloe} & surface masks (conf.\ 0.15) and RANSAC planes, 1 frame/s \\
    Detection          & YOLOE-26x-seg~\cite{yoloe,yolo26} & 715 object phrases, conf.\ 0.10, kept at score $\ge$0.25 \\
    Crop features      & CLIP ViT-B/32~\cite{clip} & RoIAlign crops, unit-norm features \\
    Captions, labels   & Qwen3.5-2B~\cite{qwen35} & 1\,fps, longer side 512, $\le$48 tokens (labels: 1280, $\le$256) \\
    Embeddings         & Qwen3-VL-Embedding-2B~\cite{qwen3vlemb} & frame ($\le$320$\times$240) and caption per second, 1,024-d \\
    \midrule
    \rowcolor{groupGray}\multicolumn{3}{@{}l}{\textit{Query-aware reasoning}} \\
    Plan, selection, answer & Qwen3.5-9B~\cite{qwen35} (frozen) & $\le$3 calls, greedy, thinking off, answering input $\le$$B{=}12$k tokens with $\le$32 frames \\
    \bottomrule
  \end{tabular}
\end{table*}
This section explains how the answering input is bounded, the configuration of \method, how the compared methods are run, and how answering-input tokens and complete-response latency are measured.

\subsection{Real-Time Budget and Input Frames}
\label{sec:supp_budget}
Flash-VStream~\cite{flashvstreamrt} targets response times of approximately one second and reports that an MLLM on a single A100 GPU meets this criterion with at most 12,000 visual tokens.
Following this setting, we bound the input of the answering MLLM by $B{=}12$k tokens.
Unlike the visual-token budget of Flash-VStream, $B$ counts visual and text tokens together, and it applies to every query rather than on average.
The original benchmarks evaluate frame-based MLLMs with 64 uniform frames on UCS-Bench and 128 on OVO-S-Bench, which exceed $B$ for most questions (up to 16.7k and 27.0k tokens, respectively).
We therefore use 32 uniformly sampled frames from $[0,t_q]$ for our \emph{Qwen3.5-9B-online} baseline, keeping its input within $B$ on both benchmarks (at most 8.5k and 6.9k tokens, respectively).
We use the same 32-frame setting for the other uniform-frame models.
Every input of \method\ stays below $B$ (at most 11,944 tokens on UCS-Bench and 9,826 on OVO-S-Bench over all questions).
Rows copied from the original papers follow their default settings and are reported for reference, and all rows run by us use all 8,114 UCS-Bench and 1,722 OVO-S-Bench questions.
Memory construction runs in a separate process as the stream arrives, and the complete-response latency covers query-time processing from question arrival to answer completion (\cref{sec:supp_latency}).

\subsection{Configuration of \method}
\label{sec:supp_config}
\Cref{tab:config} lists the models and settings of \method.
All of them run on one H200 GPU with the same settings on both benchmarks.
\Cref{sec:supp_memory,sec:supp_ground} describe the online memory construction and the query-aware reasoning.

\subsection{Baseline Implementations}
\label{sec:supp_baselines}
\paragraph{Qwen3.5-9B-online.}
\label{sec:supp_bl_uniform}
This baseline runs the released Qwen3.5-9B checkpoint on 32 frames sampled uniformly from $[0, t_q]$, given as separate images, the same input form as our answering MLLM.
The frames follow the official frame-sampling code of each benchmark and are resized to 512 pixels on the longer side.
It uses the official prompt and answer parser of each benchmark, with greedy decoding and thinking turned off.

\paragraph{Stream3D-VLM.}
\label{sec:supp_bl_stream3d}
We evaluate the released Stream3D-VLM-4B checkpoint in its streaming mode, which reads frames at 1\,fps into the key-value cache and appends the question at $t_q$.
The released code defines the voxel compression of the paper but never calls it, so the cache grows with the length of the video.
We therefore stop adding frames at 60k visual tokens, which is reached before $t_q$ for 60.8\% of the UCS-Bench questions, and these questions are answered from the beginning of the stream only.
This streaming setting reaches 32.4 on UCS-Bench and 31.40 on OVO-S-Bench.
To avoid truncating the observed history while keeping the input bounded, we instead give the model 32 frames sampled uniformly from $[0, t_q]$ (7.8k and 6.6k tokens on average), which reaches 34.7 and 39.34 and is reported in \Cref{tab:ucs_main,tab:ovo_main}.

\label{sec:supp_bl_memory}
\paragraph{ReMEmbR.}
\label{sec:supp_bl_remembr}
We follow the official implementation of ReMEmbR~\cite{remembr} and evaluate it on both benchmarks.
Following the original captioning procedure, Qwen3.5-9B generates captions for every 3\,s video segment, which are stored with their timestamps in a Milvus Lite database.
Since the benchmarks do not provide odometry, we set all positions to the origin and restrict retrieval to segments observed up to $t_q$.
At query time, the Qwen3.5-9B agent searches the database using text, time and position retrieval tools, averaging 3.7 agent calls and 3.8 tool calls per question on UCS-Bench (3.6 and 3.5 on OVO-S-Bench).
The retrieved captions are then combined with the same 32 uniformly sampled frames for final answering.

\paragraph{DAAAM.}
\label{sec:supp_bl_daaam}
We follow the official implementation of DAAAM~\cite{daaam}, which assumes access to depth and camera odometry in its original robotic setting.
Since neither is provided by UCS-Bench or OVO-S-Bench, we adapt its input pipeline using depth and camera poses estimated by StreamVGGT, with metric scaling from DA3.
We run DAAAM on frames sampled at 1\,fps.
As its object entries are estimated from the full video, we retain only objects first observed up to $t_q$.
At query time, the memory is rendered as text containing the distance traveled and previous camera positions, followed by up to 120 frequently observed objects.
Each object includes its description, distance and direction relative to the camera at $t_q$, height relative to eye level, and observation times.
The resulting memory text is combined with the same 32 uniformly sampled frames and provided to Qwen3.5-9B for answering.

\paragraph{DirectMe.}
\label{sec:supp_bl_directme}
We follow the official implementation of DirectMe~\cite{ucsbench}, originally proposed for UCS-Bench, and evaluate it on both UCS-Bench and OVO-S-Bench.
The released pipeline uses Qwen3-VL-8B~\cite{bai2025qwen3}, processes the video at 1\,fps, updates its scene graph in 300-frame chunks, and retrieves up to 32 graph nodes per question.
We first evaluate the original Qwen3-VL-8B configuration.
For a comparison with the same answering backbone as \method, we also replace only the answering MLLM with Qwen3.5-9B, keeping DirectMe's memory, retrieved keyframes and prompts unchanged.
On OVO-S-Bench, the 90 questions unsupported by the released implementation are answered using 32 uniformly sampled frames with the corresponding answering MLLM.
We retain the released keyframe retrieval behavior, which may select frames after $t_q$.

\subsection{Answering-Input Tokens and Complete-Response Latency}
\label{sec:supp_latency}
\begin{figure}[t]
  \centering
  \includegraphics[width=\linewidth]{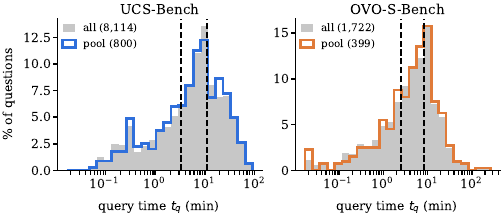}   %
  \caption{\textbf{Distribution of Query Times.} Percentage of questions per bin for the full benchmarks (gray) and the fixed sampled pool (colored outlines). Dashed lines indicate the boundaries of the three query-time groups, each defined by dividing the benchmark's questions into thirds after sorting by $t_q$.}
  \label{fig:tqdist}
  \vspace{6pt}
  \centering
\footnotesize
\setlength{\tabcolsep}{11pt}   %
\captionof{table}{\textbf{Sampled Question Pool.} Number of questions in each category and in the fixed sampled pool, grouped into short, mid and long query times by the terciles of each benchmark, with boundaries at 198 and 657\,s on UCS-Bench and at 150 and 504\,s on OVO-S-Bench. Sample counts are approximately proportional to category size and distributed as evenly as possible across the terciles containing eligible questions.}
\label{tab:latpool}
\begin{tabular}{@{}lrrrrr@{}}
\toprule
 & & \multicolumn{4}{c}{Sampled pool} \\
\cmidrule(l){3-6}
Category & All & short & mid & long & total \\
\midrule
\multicolumn{6}{@{}>{\columncolor{ucsC}[0pt][0pt]}l@{}}{\textit{UCS-Bench}} \\   %
My Traj. & 1,314 & 44 & 43 & 43 & 130 \\
Obj. Traj. & 437 & 15 & 14 & 14 & 43 \\
Ego-centric & 806 & 27 & 26 & 26 & 79 \\
Relative & 1,258 & 42 & 41 & 41 & 124 \\
Distance & 644 & 21 & 21 & 21 & 63 \\
Reachability & 817 & 27 & 27 & 27 & 81 \\
Obj. Category & 871 & 29 & 29 & 28 & 86 \\
Obj. Quantity & 1,967 & 65 & 65 & 64 & 194 \\
\midrule
Total & 8,114 & 270 & 266 & 264 & 800 \\
\midrule
\multicolumn{6}{@{}>{\columncolor{ovoC}[0pt][0pt]}l@{}}{\textit{OVO-S-Bench}} \\
L1.1 & 167 & 13 & 13 & 13 & 39 \\
L1.2 & 194 & 15 & 15 & 15 & 45 \\
L1.3 & 268 & 21 & 21 & 20 & 62 \\
L2.1 & 225 & 18 & 17 & 17 & 52 \\
L2.2 & 168 & 13 & 13 & 13 & 39 \\
L2.3 & 147 & 12 & 11 & 11 & 34 \\
L3.1 & 150 & 12 & 12 & 11 & 35 \\
L3.2 & 63 & 5 & 6 & 4 & 15 \\
L3.3 & 66 & 5 & 5 & 5 & 15 \\
L4.1 & 131 & 10 & 10 & 10 & 30 \\
L4.2 & 90 & 0 & 7 & 14 & 21 \\
L4.3 & 53 & 4 & 4 & 4 & 12 \\
\midrule
Total & 1,722 & 128 & 134 & 137 & 399 \\
\bottomrule
\end{tabular}
\end{figure}
\paragraph{Protocol.}
Every method runs on one H200 GPU at batch size 1 with no other process on the GPU, using its default settings, including its own frame sampling.
We assume that the memory built from the observations up to $t_q$ is available when the question arrives, as for the frames and caches of the other methods, and report the construction cost of \method\ in \Cref{tab:construct}.
The complete-response latency is measured from the arrival of the question to the end of answer generation, and for \method\ it includes planning, retrieval, the spatial memory readouts and maps, and answering.
The number of answering-input tokens counts only the multimodal input of the answering MLLM, after any compression or retrieval and without the planning and window-selection calls, as in \Cref{tab:ucs_main,tab:ovo_main}.

\paragraph{Sampled pool.}
Because the computational cost of several methods depends on the observed stream length, we measure answering-input tokens and complete-response latency on a fixed pool of 1,199 questions (800 from UCS-Bench and 399 from OVO-S-Bench, \Cref{tab:latpool}).
For each benchmark, we sort all questions by query time $t_q$ and divide them into three equal-sized groups.
We then sample questions within each category (eight UCS-Bench subtypes and twelve OVO-S-Bench subtasks), allocating approximately equal numbers across the three groups where available and allocating the total number of samples roughly in proportion to category size.
The pool is sampled once with a fixed seed and shared across all methods.

\begin{table}[t]   %
\centering
\footnotesize
\setlength{\tabcolsep}{3pt}
\renewcommand{\arraystretch}{0.9}
\caption{\textbf{Answering-Input Tokens and Complete-Response Latency on UCS-Bench.} Mean, median (Med.) and 90th percentile (P90) over the 800 UCS-Bench questions of the sampled pool, for the measured rows of \Cref{tab:ucs_main}. The \# Tokens of + ReMEmbR counts its final answering call (41.6k over all its calls).}
\label{tab:latdist_ucs}
\begin{tabular}{@{}l ccc ccc@{}}
\toprule
 & \multicolumn{3}{c}{\# Tokens} & \multicolumn{3}{c}{Time (s)} \\
\cmidrule(lr){2-4}\cmidrule(lr){5-7}
Model & Mean & Med. & P90 & Mean & Med. & P90 \\
\midrule
Qwen2.5-VL & 15.0k & 16.5k & 21.1k & 1.12 & 1.18 & 1.59 \\
Qwen3-VL & 11.8k & 12.7k & 16.8k & 0.91 & 0.93 & 1.33 \\
InternVL3 & 15.1k & 16.9k & 16.9k & 0.88 & 0.98 & 1.03 \\
InternVL3.5 & 15.1k & 16.8k & 16.9k & 0.93 & 1.03 & 1.08 \\
Qwen3.5 & 11.8k & 12.7k & 16.8k & 0.87 & 0.89 & 1.24 \\
\midrule
Spatial-MLLM & 8.4k & 8.3k & 10.7k & 3.23 & 3.17 & 4.54 \\
SenseNova-SI & 15.1k & 16.9k & 16.9k & 0.88 & 0.97 & 1.02 \\
Cambrian-S & 3.8k & 3.7k & 4.9k & 1.17 & 1.16 & 1.24 \\
\midrule
Flash-VStream & 6.5k & 5.9k & 10.0k & 0.35 & 0.35 & 0.49 \\
Dispider & 4.3k & 4.7k & 4.8k & 1.40 & 0.97 & 3.26 \\
VideoChat-Online & 1.4k & 1.5k & 1.5k & 1.58 & 0.99 & 3.95 \\
\midrule
Stream3D-VLM & 7.8k & 8.4k & 8.5k & 2.79 & 3.07 & 3.15 \\
\midrule
DirectMe (Qwen3-VL) & 5.4k & 6.3k & 9.9k & 0.77 & 0.83 & 1.33 \\
DirectMe (Qwen3.5-9B) & 5.5k & 6.4k & 9.9k & 0.76 & 0.86 & 1.37 \\
Qwen3.5-9B-online & 6.3k & 6.5k & 8.6k & 0.47 & 0.45 & 0.64 \\
+ DAAAM & 12.8k & 14.2k & 16.5k & 0.62 & 0.64 & 0.81 \\
+ ReMEmbR & 9.8k & 10.0k & 13.2k & 12.08 & 9.83 & 22.56 \\
\textbf{+ \method\ (ours)} & 7.1k & 7.6k & 10.8k & 1.25 & 1.16 & 1.69 \\
\bottomrule
\end{tabular}
\vspace{8pt}
\centering
\footnotesize
\setlength{\tabcolsep}{3pt}
\renewcommand{\arraystretch}{0.9}
\caption{\textbf{Answering-Input Tokens and Complete-Response Latency on OVO-S-Bench.} As in \Cref{tab:latdist_ucs}, over the 399 OVO-S-Bench questions and the rows of \Cref{tab:ovo_main} (+ ReMEmbR: 33.5k over all its calls).}
\label{tab:latdist_ovo}
\begin{tabular}{@{}l ccc ccc@{}}
\toprule
 & \multicolumn{3}{c}{\# Tokens} & \multicolumn{3}{c}{Time (s)} \\
\cmidrule(lr){2-4}\cmidrule(lr){5-7}
Model & Mean & Med. & P90 & Mean & Med. & P90 \\
\midrule
Qwen2.5-VL & 25.3k & 23.4k & 32.7k & 2.10 & 1.90 & 2.85 \\
Qwen3-VL & 20.0k & 18.8k & 25.0k & 1.26 & 1.14 & 1.78 \\
Qwen3.5 & 20.0k & 18.8k & 25.0k & 1.39 & 1.28 & 1.85 \\
InternVL-3.5 & 32.2k & 33.3k & 33.3k & 2.30 & 2.37 & 2.44 \\
\midrule
Spatial-MLLM & 13.1k & 11.7k & 16.3k & 6.38 & 5.27 & 9.16 \\
Cambrian-S & 5.4k & 4.7k & 7.1k & 2.35 & 2.33 & 2.48 \\
VST-7B-SFT & 13.2k & 11.7k & 16.3k & 1.18 & 1.04 & 1.60 \\
SenseNova-SI-1.5 & 32.3k & 33.3k & 33.3k & 2.09 & 2.15 & 2.23 \\
\midrule
Flash-VStream & 6.4k & 5.9k & 8.6k & 0.34 & 0.35 & 0.42 \\
StreamForest & 5.9k & 6.3k & 6.5k & 0.76 & 0.82 & 0.87 \\
StreamingVLM & 11.6k & 11.6k & 16.3k & 1.78 & 1.78 & 2.52 \\
HERMES & 5.2k & 6.1k & 6.2k & 0.05 & 0.05 & 0.07 \\
FluxMem & 6.6k & 7.4k & 9.7k & 2.65 & 3.23 & 4.46 \\
\midrule
Stream3D-VLM & 6.6k & 6.0k & 8.3k & 2.30 & 2.01 & 3.10 \\
\midrule
DirectMe (Qwen3-VL) & 3.1k & 0.7k & 6.4k & 0.50 & 0.17 & 1.15 \\
DirectMe (Qwen3.5-9B) & 3.2k & 0.7k & 6.5k & 0.48 & 0.17 & 1.17 \\
Qwen3.5-9B-online & 5.2k & 4.8k & 6.4k & 0.35 & 0.32 & 0.47 \\
+ DAAAM & 11.3k & 13.0k & 14.4k & 0.54 & 0.55 & 0.66 \\
+ ReMEmbR & 8.1k & 8.3k & 10.7k & 9.64 & 8.25 & 15.36 \\
\textbf{+ \method\ (ours)} & 3.8k & 3.4k & 7.5k & 0.98 & 0.85 & 1.84 \\
\bottomrule
\end{tabular}

\end{table}
\begin{table}[t]
\centering
\caption{\textbf{Breakdown of Complete-Response Latency and Tokens.} Mean time (s) and MLLM input/output tokens per question on the sampled pool (800 UCS-Bench and 399 OVO-S-Bench questions). Stage times are averaged over all questions, while tokens are averaged over calls to each MLLM stage. Window selection is invoked for 634 UCS-Bench and 195 OVO-S-Bench questions, and maps are rendered for 162 and 135 questions, respectively.}
\label{tab:latstage}
\footnotesize
\setlength{\tabcolsep}{3.5pt}
\begin{tabular}{@{}l ccc ccc@{}}
\toprule
 & \multicolumn{3}{c}{\cellcolor{ucsC}UCS-Bench} & \multicolumn{3}{c}{\cellcolor{ovoC}OVO-S-Bench} \\
\cmidrule(lr){2-4}\cmidrule(lr){5-7}
Stage & Time & In & Out & Time & In & Out \\
\midrule
Planning (MLLM) & 0.29 & 921 & 48 & 0.28 & 893 & 47 \\
Window selection (MLLM) & 0.17 & 879 & 15 & 0.10 & 762 & 14 \\
Assembly & 0.11 & -- & -- & 0.01 & -- & -- \\
Rendering memory text & 0.08 & -- & -- & 0.08 & -- & -- \\
Rendering maps & 0.17 & -- & -- & 0.26 & -- & -- \\
Answering (MLLM) & 0.42 & 7,072 & 2 & 0.24 & 3,815 & 2 \\
\midrule
Total per question & 1.25 & 8,689 & 61 & 0.98 & 5,080 & 55 \\
\bottomrule
\end{tabular}
\end{table}
The sampled pool covers short, middle, and long query times, with median and mean query times close to those of the full benchmarks (409 vs.\ 411\,s and 679 vs.\ 677\,s on UCS-Bench, 314 vs.\ 288\,s and 534 vs.\ 530\,s on OVO-S-Bench, \Cref{fig:tqdist}).
\Cref{tab:latdist_ucs,tab:latdist_ovo} report the mean, median and 90th percentile of answering-input tokens and complete-response latency.
Some methods show substantial latency variation, \eg, the mean complete-response latencies of Dispider and VideoChat-Online exceed their medians by 45\% and 60\% on UCS-Bench, whereas \method\ has a 90th-percentile complete-response latency of 1.69\,s.

\paragraph{Cost breakdown of \method.}
\Cref{tab:latstage} reports the complete-response latency and token usage of each stage.
The average complete-response latency is 1.25\,s on UCS-Bench and 0.98\,s on OVO-S-Bench, decreasing to 1.05\,s and 0.68\,s for questions that do not require map rendering.
Planning and window selection each use fewer than 1k input tokens per call.
Including these intermediate calls, the total query-time MLLM input averages 8.7k and 5.1k tokens per question, compared with 7.1k and 3.8k for the final answering call alone.
Preparing candidate images for window selection takes 0.04\,s and 0.02\,s on average and is not included in this latency.
Rendering the spatial memory text takes 0.08\,s on average, while map rendering becomes more expensive as more depth points accumulate over time.

\section{Online Spatial Memory Construction}
\label{sec:supp_memory}

\begin{figure*}[t]
  \centering
  \includegraphics[width=\linewidth]{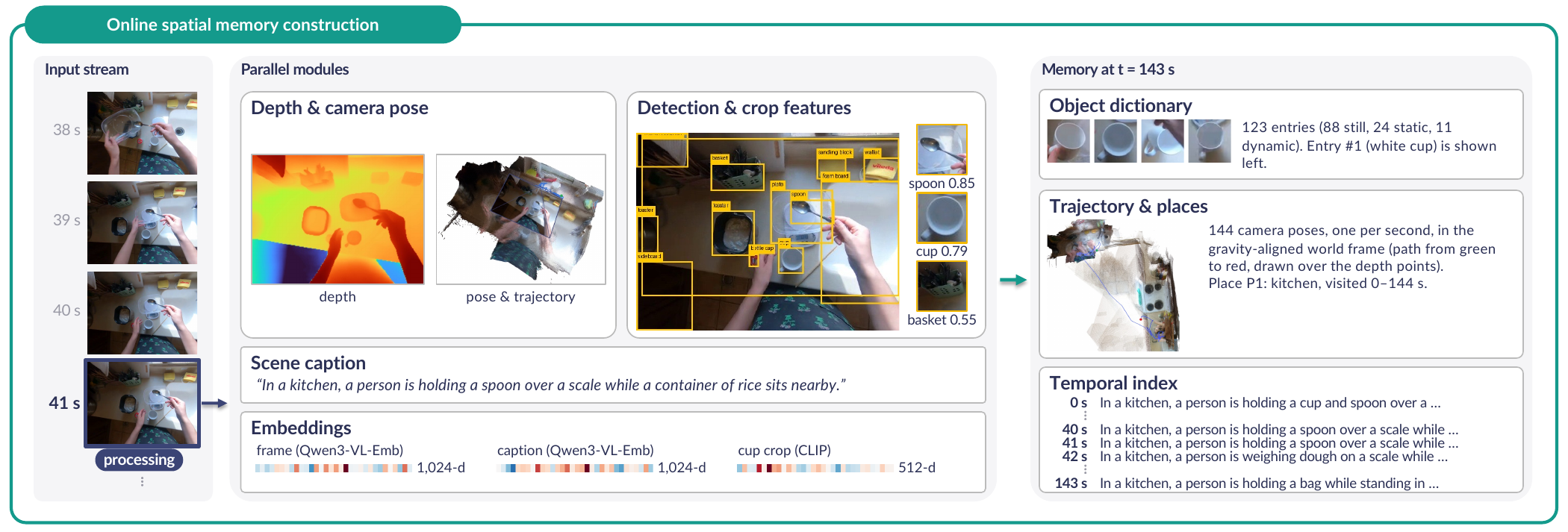}   %
  \caption{\textbf{Online Spatial Memory Construction.} The kitchen stream of \cref{fig:dictbuild}, with actual values. The parallel modules process every incoming frame (here at $t=41$\,s) and fill the three memory components, shown at $t=143$\,s. The trajectory, the places and the temporal index are stored as the modules produce them, and the object dictionary is built as detailed in \cref{fig:dictbuild}. The temporal index lists the captions of a few seconds only, and ``\dots'' marks the omitted ones.}
  \label{fig:memory}
\end{figure*}
\Cref{fig:memory} illustrates each step on a real stream.

\subsection{Parallel Modules}
Frames are sampled at 2\,fps, and each model runs as an independent module on the same GPU (\Cref{tab:config}).
Every output is stamped with the capture time of its frame.
Detections, crop features, captions and embeddings are never revised, and the depth and pose of a frame are fixed once it leaves the DA3 window.

\paragraph{Depth and camera poses.}
DA3-Nested-Giant-Large-1.1~\cite{da3} processes frames using a sliding window of 8 frames (longer side 504) with a stride of 2, updating depth maps and camera poses every second.
Consecutive windows share 6 frames, which are used to align each new window with the accumulated trajectory through a rigid SE(3) transformation.
Each camera pose is fixed once its frame leaves the sliding window.
We use this configuration to support per-second updates to the spatial memory.

\paragraph{Surface-based orientation alignment.}
Monocular reconstruction does not provide a gravity direction, and egocentric videos often contain downward-facing views without a visible horizon.
We therefore align the reconstructed map using horizontal surfaces such as floors, tables and countertops.
At 1\,fps, YOLOE-11L-seg~\cite{yoloe} segments these surfaces, and RANSAC fits up to two planes to the depth points within each mask.
We use a mask confidence threshold of 0.15 and confident depth points within 8\,m, with a RANSAC inlier threshold of 1.5\% of the median depth and at least 150 inliers per plane.
Each plane normal is oriented toward the camera and transformed into the world coordinate frame using the corresponding camera pose.

We aggregate all plane normals observed up to the current time and identify the normal whose $12^\circ$ cone contains the largest number of plane points.
The up direction is estimated as the point-weighted mean of the normals within this cone.
This aggregation favors consistent horizontal surfaces while reducing the influence of incorrectly segmented vertical surfaces.
Finally, we apply a single rotation to align the estimated up direction with the vertical axis.
The up direction is re-estimated as new normals arrive, and the memory at $t_q$ uses the rotation estimated from the normals up to $t_q$.
This changes only the global orientation of the reconstructed map, without re-estimating depth, camera poses or window registration, and preserves the relative geometry of the trajectory and reconstructed points.

\begin{figure*}[t]
  \centering
  \includegraphics[width=\linewidth]{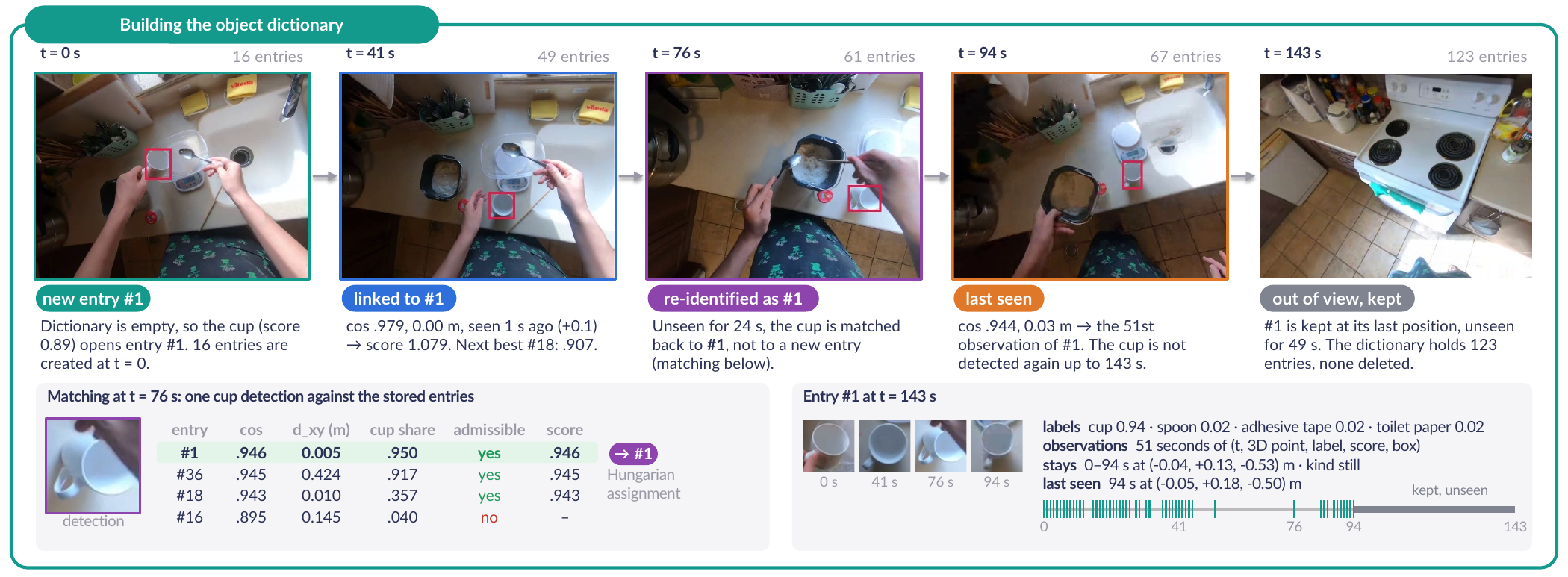}
  \caption{\textbf{Building the Object Dictionary.} An example of a white cup tracked in a UCS-Bench video from 0 to 143\,s, using actual matching values. Top: Selected observations show how the cup creates entry \#1 at 0\,s, is linked to the same entry at 41\,s, and is re-identified at 76\,s after 24\,s without observation. It is last seen at 94\,s and remains in the dictionary after leaving the view. Bottom left: Candidate matches at 76\,s. Three entries satisfy the matching criteria with similar appearance scores, and Hungarian assignment over all admissible pairs in the frame associates the cup with entry \#1. Here, $c$ is the cosine similarity between the CLIP crop feature and the appearance anchor, $d_{xy}$ is the horizontal distance to the stored position ($\delta_{ij}$ in \cref{eq:gate}), and cup share is the fraction of past detections labeled as cup. Bottom right: The stored observations, labels and spatial history of entry \#1 at 143\,s.}
  \label{fig:dictbuild}
\end{figure*}
\paragraph{Object detection.}
YOLOE-26x-seg~\cite{yoloe,yolo26} detects objects using a fixed vocabulary of 715 object phrases with a confidence threshold of 0.10.
The original YOLOE vocabulary contains 4,585 classes, including many near-synonyms that can assign different labels to the same object across observations.
To reduce this ambiguity, we retain 600 classes and add 115 object phrases that are not in the original list, resulting in 715 phrases in total.

\paragraph{Crop features.}
Each detected box is cropped using RoIAlign and encoded by CLIP ViT-B/32~\cite{clip} into a unit-normalized appearance feature $\mathbf{e}_d$.
These features are used to associate detections with persistent object instances in the object dictionary (\cref{sec:supp_dict}).

\paragraph{Scene captions and on-screen labels.}
Qwen3.5-2B~\cite{qwen35} generates a short caption for one frame per second (longer side 512, at most 48 output tokens).
The captions describe places and actions, such as \emph{``in the kitchen, a person is putting a cup into the sink''}, that are not captured by object detections alone.
Some OVO-S-Bench videos contain overlaid text labels identifying rooms or objects (\eg, \emph{``Room A''}).
For these videos, the same model also reads the on-screen labels at 1\,fps (longer side at most 1280, at most 256 output tokens) and records their observation times.
Both prompts are provided in \Cref{tab:prompt_mem}.

\paragraph{Embeddings.}
Qwen3-VL-Embedding-2B~\cite{qwen3vlemb} encodes each frame (at most $320{\times}240$ pixels) and its caption into 1,024-dimensional embeddings at 1\,fps.

\paragraph{Videos released at 1\,fps.}
The depth and pose module normally processes frames sampled at 2\,fps using an 8-frame sliding window with a stride of 2.
However, the 20 synthetic-edit videos in OVO-S-Bench (part of L3.2) are released at 1\,fps.
For these videos, we use the same window size and stride on the available frames, resulting in 8-second windows updated every 2 seconds.
Windows at query times are recomputed using the available 1\,fps frames.
Downstream modules configured for 2\,fps, including detection, crop feature extraction and object dictionary updates, reuse the most recently observed frame to maintain their expected input rate.
This preserves causality by avoiding frames after the current timestamp.
This exception affects 20 of the 1,722 OVO-S-Bench questions.
All other videos provide the 2\,fps input used by the depth and pose pipeline.

\subsection{Object Dictionary}
\label{sec:supp_dict}
\Cref{fig:dictbuild} illustrates how an object instance is maintained over time in a real video stream.
The object dictionary stores persistent instances indexed by unique IDs.
Entries are never deleted, allowing previously observed objects to be retrieved even after they leave the camera view.

\paragraph{Entries and appearance anchors.}
Each entry $a_j$ stores
\begin{enumerate*}[label=(\roman*)]
  \item an appearance anchor $\mathbf{m}_j$, defined as the normalized mean of the crop features from its $K{=}10$ most recent detections,
  \item a label distribution $h_j(\ell)$, representing the fraction of detections assigned label $\ell$, with the five most frequent labels retained,
  \item timestamped observations $\{(t_d, b_d, \ell_d, \mathbf{x}_d)\}$ containing the time, bounding box, label and 3D position, and
  \item the instance position, stays and location changes derived from these observations.
\end{enumerate*}
The appearance anchor supports instance association across observations, together with spatial proximity and label evidence.
At query time, the anchor and label distribution are also used to retrieve entries relevant to objects mentioned in the question (\cref{eq:anchor_score}).

\paragraph{Filtering.}
Although the detector operates with a confidence threshold of 0.10, only detections at integer-second timestamps with confidence at least 0.25 are added to the dictionary.
Person detections are excluded.
Detections with a median depth greater than 8\,m are stored without a valid 3D position.
At query time, only entries observed for at least two seconds are considered when matching objects mentioned in the question.

\paragraph{Lifting to 3D.}
Each detection is assigned a 3D point $\mathbf{x}_d$ using the depth map and camera pose of its frame.
We trim 15\% from each side of the bounding box and retain pixels belonging to both the more confident and nearer halves of its depth points.
Their back-projected 3D points are averaged to obtain $\mathbf{x}_d$.
The resulting position is expressed in the world coordinate frame, whose origin is the first camera and whose vertical axis is aligned using horizontal surfaces.
This allows positions observed at different times to be compared directly.
Once a detection is associated with an entry, its observation is appended to the entry's history, from which the instance position and stays are updated.

\paragraph{Instance matching.}
At each second, new detections are matched to existing entries.
For detection $i$ and entry $j$, we define the appearance similarity as $c_{ij} = \mathbf{e}_i^\top \mathbf{m}_j$ and the horizontal distance as $\delta_{ij}$, measured between $\mathbf{x}_i$ and the median position of the entry's ten most recent observations.
A pair is admissible if
\begin{equation}
  \begin{aligned}
  & \delta_{ij} \le \delta_{\max} \wedge \Big[ \big(c_{ij} \ge \tau \wedge h_j(\ell_i) \ge \rho\big) \vee c_{ij} \ge \tau_{\text{hi}} \\
  & \quad \vee \big(c_{ij} \ge \tau_{\text{lo}} \wedge \delta_{ij} \le \delta_{\text{near}} \wedge h_j(\ell_i) \ge \rho\big) \Big],
  \end{aligned}
  \label{eq:gate}
\end{equation}
with $\delta_{\max}{=}1$\,m, $\delta_{\text{near}}{=}0.3$\,m, $\tau{=}0.85$, $\tau_{\text{hi}}{=}0.95$, $\tau_{\text{lo}}{=}0.80$ and $\rho{=}0.15$.
This rule combines spatial proximity, appearance similarity and label evidence.
A higher appearance similarity is required when the label does not agree, while nearby detections with compatible labels are allowed a lower similarity threshold.
When depth is unavailable, a pair is admitted based on appearance alone if $c_{ij} \ge 0.90$.
We also allow a continuity match when the entry was observed within the previous 2\,s, the position difference is at most 15\,cm and $c_{ij} \ge 0.83$.

We use Hungarian assignment to match admissible pairs one-to-one, maximizing the total appearance similarity with an additional 0.1 for continuity matches.
Unassigned detections overlapping an assigned detection in the same frame (IoU $\ge 0.5$) are merged into its entry, while the remaining detections create new entries.
Since appearance anchors and past positions are retained, an object can be re-identified after a long absence when it reappears near its stored location.

\paragraph{Stays and location changes.}
Entries whose detections are predominantly ($\ge 50\%$) labeled as static fixtures, such as sinks, counters, stoves, tables and shelves, retain the median position of their first ten observed seconds.
For other entries, timestamped positions are grouped into \emph{stays}, defined as maximal intervals in which the object remains within 0.3\,m of a running median position.
A single outlying observation is ignored, while two consecutive observations outside this range start a new stay.
Consecutive stays separated by more than 0.3\,m produce a movement event with its timestamp and displacement.
An observation after more than 15\,s of absence produces a reappearance event.
For efficient retrieval, entries are indexed by label, observation time and spatial location using a 0.5\,m horizontal grid.

\subsection{Trajectory and Places}
\label{sec:supp_traj}
We combine the camera trajectory estimated by DA3 with place names extracted from scene captions.
The trajectory stores the camera position $\mathbf{c}_t$ and heading (yaw) $\psi_t$ at each second in a shared coordinate frame.
The origin is the first camera position, and the initial heading defines the first horizontal axis.
Floors are identified from a histogram of camera heights with 0.2\,m bins.
We retain bins containing at least 3\% of the seconds, merge floor levels within 0.9\,m, and assign floor changes lasting less than 15\,s to the previous floor.

Place names are extracted from captions without providing the captioning model with a predefined place vocabulary.
The first place mention in each caption is mapped to one of 16 place types (\eg, kitchen, bedroom, corridor, office and outdoor) using keyword rules, or left unassigned if no place is identified.
The per-second labels are smoothed using a 5\,s majority filter, and consecutive intervals lasting at least 3\,s form \emph{visits}.
Each visit stores its time interval and mean camera position.
Visits with the same place type and floor within 3\,m are grouped into a single place.

On-screen labels are positioned at the mean camera location over their observation intervals, with object labels placed 2\,m ahead along the camera heading.
The resulting trajectory, places and labels support the \texttt{motion}, \texttt{places}, \texttt{revisit} and \texttt{map} readouts.

\subsection{Temporal Index}
The temporal index stores the scene caption, frame embedding and caption embedding for each second of the video.
For videos containing on-screen labels, the recognized labels and their observation times are also recorded.
These labels are positioned along the trajectory as described in \cref{sec:supp_traj} and used to construct the label map.
Temporal evidence retrieval searches the index (\cref{sec:supp_ground}), and the captions corresponding to retrieved frames are provided to the answering MLLM.

\subsection{Causality, Real-Time Construction and Memory Size}
\label{sec:supp_causal}
\paragraph{Causality.}
The memory accessed by a question at $t_q$ contains only detections, captions and camera poses derived from observations up to $t_q$.
DA3 normally processes sliding windows ending at half-second timestamps, so a frame at integer second $t$ would otherwise be processed together with the future frame at $t{+}0.5$\,s.
To avoid this, we run an additional window ending at $t$ when that frame arrives.
This window is aligned to the existing trajectory using its seven preceding frames, and its depth and pose estimates are used until the regular window updates them 0.5\,s later.

Memory construction is incremental.
At each second, a single CPU process associates new detections with existing entries once the corresponding detections, crop features and geometry are available.
Earlier observations are not reprocessed.
For benchmark evaluation, we reconstruct the memory at each query time by replaying the stream up to $t_q$ using the same rules and functions as the online system.

\paragraph{Real-time construction.}
The perception modules run on one H200 GPU, with each module requiring less than one second of computation per video second (\Cref{tab:construct}).
Surface-based orientation alignment takes 0.09\,s per video second on average, approximately 0.05\,s each for surface segmentation and plane fitting.
The memory merger uses the latest available alignment without waiting for a new estimate.
Merging new detections, including 3D lifting, instance association and orientation updates, takes 0.03\,s per second in the median (0.05\,s at the 90th percentile) on a single CPU process.
This construction keeps pace with the incoming stream without accumulating processing delay over time.

When a question arrives, the memory up to $t_q$ is exported by deriving floors, places, stays and location changes.
This takes 0.28\,s in the median.
Unlike incremental construction, the cost of query-time export increases with memory size, reaching 0.92\,s in our online evaluation.
The memory up to $t_q$ becomes available after a median of 0.56\,s and a maximum of 1.5\,s following question arrival.

\begin{table}[t]
  \centering
  \footnotesize
  \setlength{\tabcolsep}{4pt}
  \caption{\textbf{Memory Size.} Storage measured up to the last query time of each stream, across 786 streams from UCS-Bench (532) and OVO-S-Bench (254). OVO-S-Bench has 339 video files, but its 85 videos with overlaid labels are versions of 45 of its original videos and share their memory. The average stream duration is 17.6\,min, with a maximum of 4.5\,h. KB/s denotes storage per video second. Frames retained for temporal evidence retrieval are reported separately and excluded from the structured memory total.}
  \label{tab:memsize}
  \begin{tabular}{@{}lrrr@{}}
    \toprule
    Component & KB/s & Mean (MB) & Max (MB) \\
    \midrule
    \rowcolor{groupGray}\multicolumn{4}{@{}l}{\textit{Object dictionary}} \\
    Entries               & 0.82 & 0.86 & 8.05 \\
    Appearance anchors    & 1.07 & 1.13 & 16.18 \\
    Crop features of detections & 8.98 & 9.47 & 90.81 \\
    \rowcolor{groupGray}\multicolumn{4}{@{}l}{\textit{Trajectory and places}} \\
    Trajectory            & 0.03 & 0.03 & 0.57 \\
    Places and indices    & 0.06 & 0.07 & 0.80 \\
    \rowcolor{groupGray}\multicolumn{4}{@{}l}{\textit{Temporal index}} \\
    Captions              & 0.15 & 0.16 & 2.42 \\
    Frame embeddings      & 2.05 & 2.16 & 33.14 \\
    Caption embeddings    & 2.05 & 2.16 & 33.14 \\
    \midrule
    Memory total          & 15.20 & 16.04 & 160.20 \\
    \midrule
    Stored frames (2\,fps JPEG) & 120.66 & 127.33 & 1,703.35 \\
    \bottomrule
  \end{tabular}
\end{table}
\paragraph{Memory size.}
The structured memory grows approximately linearly with video duration (\Cref{tab:memsize}).
Across 786 streams from both benchmarks, it requires 15.2\,KB per video second, with an average size of 16.0\,MB and a maximum of 160\,MB at the last query time.
Most of this storage is used for detection crop features and per-second embeddings, while object entries and their appearance anchors require about 1.9\,KB per video second.
Depth maps are used for lifting detections into 3D and are not retained in memory.
Frames stored for temporal evidence retrieval require an additional 121\,KB per video second at 2\,fps and are reported separately from the structured memory.

\section{Query-Aware Reasoning}
\label{sec:supp_ground}
\begin{table*}[t]
  \centering
  \footnotesize
  \setlength{\tabcolsep}{4pt}
  \caption{\textbf{Evidence Sources and Access Rules.} The planner selects evidence sources through the \texttt{use} field. For each source, we specify the description provided to the planner, the stored information it accesses, and the rule used to retrieve or render the corresponding evidence at query time.}
  \label{tab:menu}
  \begin{tabular}{@{}l>{\raggedright\arraybackslash}p{0.27\linewidth}>{\raggedright\arraybackslash}p{0.17\linewidth}>{\raggedright\arraybackslash}p{0.40\linewidth}@{}}
    \toprule
    Source & Description provided to the planner & Stored information accessed & Retrieval or rendering rule \\
    \midrule
    \rowcolor{groupGray}\multicolumn{4}{@{}l}{\textit{Temporal evidence sources}} \\
    \texttt{recent}  & the last 4 frames (the last few seconds) & frames & the 4 most recent frames (\cref{sec:supp_temporal}) \\
    \texttt{spread}  & frames sampled evenly over the whole video so far & temporal index & retrieved windows over $[0, t_q]$, at most 32 frames at 1\,fps, with their captions \\
    \texttt{search}  & earlier frames retrieved by matching the question's objects and words & temporal index & same as \texttt{spread} \\
    \rowcolor{groupGray}\multicolumn{4}{@{}l}{\textit{Spatial memory readouts}} \\
    \texttt{objects} & remembered objects with when they were last seen and their 3D position relative to me now & dictionary, trajectory & entries matched to the question's objects (\cref{eq:anchor_score}), each with its current relative position, sighting times, stays and moves, then up to 40 frequently seen entries \\
    \texttt{boxes}   & object boxes drawn on the recent frames & detections & label, score and box of the detections in each frame shown \\
    \texttt{motion}  & a log of my own camera movement over time & trajectory & translation and rotation over the last 1 and 2\,s \\
    \texttt{depth}   & distances to the objects in the recent frames & depth, detections & distance, bearing and apparent size of up to 15 detections in the latest frame with depth, and camera height \\
    \texttt{places}  & a timeline of which room or place I was in and when & visits & visits in order and the current place \\
    \texttt{revisit} & notes on when I came back to a place seen before & trajectory & earlier intervals, excluding the last 15\,s, within 1\,m of the current position and $45^\circ$ of the current heading \\
    \texttt{map}     & a top-down map of the rooms or places and the path I walked, and a map of on-screen labels shown alone (two sentences) & trajectory, depth, places, labels & map image (\cref{sec:supp_map}) \\
    \bottomrule
  \end{tabular}
\end{table*}
\method\ uses the same frozen Qwen3.5-9B for at most three calls per question, with thinking disabled and greedy decoding.
The planning call receives only the question, answer options and $t_q$ as text (with the option images for L4.3) and generates at most 200 tokens (\Cref{tab:prompt_plan}).
The window-selection call examines $W_0$ and up to seven candidate windows, each represented by one frame (longer side 336) and its caption, together with the question, options and planning \texttt{target}.
It generates at most 60 tokens (\Cref{tab:prompt_win}) and is skipped when \texttt{recent} is the only temporal evidence source.
The final answering call receives the official benchmark prompt, up to 32 frames with their captions, and the selected spatial memory readouts within the answering-input budget $B{=}12$k (\Cref{tab:prompt_answer,tab:prompt_blocks}).
\Cref{fig:overview} of the main paper illustrates these stages.

\subsection{Plan}
\label{sec:supp_menu}
The planner receives only the question, answer options and $t_q$, without access to the video or memory.
It produces a single JSON line containing \texttt{target}, \texttt{when}, \texttt{objects} and \texttt{use}, averaging 40--55 output tokens.
Its prompt (\Cref{tab:prompt_plan}) describes each evidence source in \Cref{tab:menu} and provides rules for identifying the required temporal and spatial evidence.
For example, counting events requires past observations, while determining how the user reached a place requires the camera trajectory.
The \texttt{use} field selects one to four sources, including at least one temporal evidence source.

\subsection{Retrieve}
\label{sec:supp_retrieve}
The sources selected in \texttt{use} (\Cref{tab:menu}) are accessed through two paths, temporal evidence retrieval for \texttt{recent}, \texttt{spread} and \texttt{search}, and spatial memory readouts for the remaining seven sources.

\subsubsection{Temporal Evidence Retrieval}
\label{sec:supp_temporal}
\paragraph{Recent.}
The \texttt{recent} source retrieves the frames closest to $t_q$.
For UCS-Bench, these are sampled at $t_q$, $t_q{-}1$, $t_q{-}2$ and $t_q{-}3$\,s.
For OVO-S-Bench, they are sampled at $t_q$, $t_q{-}0.5$, $t_q{-}1$ and $t_q{-}2$\,s.
When \texttt{recent} is the only selected temporal source, these four frames are passed directly to the answering MLLM without window selection.

We follow the frame decoding procedure of each benchmark's official evaluation code, including for the uniform-frame baselines.
UCS-Bench uses frames extracted at 1\,fps and stored with the longer side resized to 512 pixels.
For OVO-S-Bench, frames are decoded from the original video at the requested timestamps and resized to 512 pixels on the longer side.

\paragraph{Spread and search.}
Both sources use the same three-step temporal retrieval procedure over $[0, t_q]$.

First, candidate windows are retrieved from the temporal index (\cref{sec:supp_memory}).
Each observed second $t \le t_q$ is scored using the cosine similarity between the question-and-options embedding and the stored frame and caption embeddings.
The two similarity scores are standardized over the observed interval and averaged.
We process timestamps in descending score order, creating a $\pm 5$\,s window around each uncovered timestamp until the total duration of candidate windows reaches 60\,s.
This yields up to seven candidates $W_1, \dots, W_K$.
Peaks within the last five seconds are skipped, and a recent-view candidate at $t_q{-}1$\,s is added as $W_0$.

Second, the frozen MLLM selects relevant windows using the prompt in \Cref{tab:prompt_win}.
Each candidate is represented by one frame and the nearest caption within 3\,s.
Given these candidates, the question, answer options and planning \texttt{target}, the MLLM selects up to three windows.

Third, we assemble the selected evidence within the answering-input budget.
Up to 32 frames are distributed evenly across the selected windows, sampling consecutive seconds at 1\,fps around each window's peak without using frames after $t_q$.
If no window is selected, the highest-ranked candidate is used.
The corresponding captions are included as text, with duplicate sentences removed.
If the estimated input exceeds $B{=}12$k tokens, we reduce the number of frames per window, retaining at least four frames in total.
Captions and spatial memory readouts are preserved, so smaller target budgets may still be exceeded once the minimum frame count is reached (\cref{sec:supp_budget_why}).

\subsubsection{Spatial Memory Readout}
\label{sec:supp_readout}
Each selected readout is rendered from the memory at $t_q$ by the rule in \Cref{tab:menu} without an MLLM call, and only \texttt{objects} encodes the question's object phrases with the CLIP text encoder.
\Cref{tab:prompt_blocks} shows excerpts of the rendered text.
The readouts are described below in the order of \cref{tab:menu}.

\paragraph{Objects.}
\texttt{objects} starts with the current time, the distance walked so far, the position of the starting point and earlier positions sampled at least 30\,s apart along the trajectory, all relative to the user.
It then lists up to twelve dictionary entries matched to the question's objects, followed by up to 40 other entries seen for at least three seconds, in decreasing number of seconds seen.
To find the question's objects, the object phrases are taken as the vocabulary terms in the question, with a preceding color, size or material word if any.
Only when the question names no object is the first phrase of the options used.
A phrase $p$ is matched against the entries seen for at least two seconds by
\begin{equation}
  s_j(p) = \cos\!\big(g(p), \mathbf{m}_j\big) + \lambda\, h_j(p),
  \label{eq:anchor_score}
\end{equation}
where $g$ is the CLIP text encoder applied to ``a photo of a $p$'' and $\lambda{=}0.1$.
We keep the top three entries per phrase and every entry whose label distribution assigns at least 0.3 to the phrase's head noun, up to twelve entries, so an object that the detector named inconsistently is still found through its appearance or any of its labels.
Each matched entry is given by its most frequent label with up to two other labels, its current position, the interval in which it was seen, the number of seconds seen and the time since it was last seen, followed by the positions of its last four stays of at least two seconds and its last four moves, \eg, \emph{``lamp \textbar{} now 5.3\,m to your left \textbar{} seen t=3-24s (22s in total), last seen 14s ago''}.
The other entries are given in one line each, with label, current position and interval.
Each position is described relative to the user, in the camera frame at $t_q$, $(\mathbf{c}_{t_q}, \psi_{t_q})$, by its horizontal distance, one of eight direction words from its bearing (\emph{straight ahead} within $20^\circ$, \emph{ahead-left} up to $70^\circ$, \emph{to your left} up to $110^\circ$, \emph{behind-left} up to $160^\circ$, \emph{behind you} beyond, and the right-hand counterparts), and its height relative to eye level when it differs by more than 0.4\,m.

\paragraph{Boxes.}
For each frame shown to the answering MLLM, \texttt{boxes} reads the latest 2\,fps detections at or before that frame, never later ones.
It lists up to 15 detections with a score of at least 0.25, in decreasing score, each as its label, score and box in 0--1000 image coordinates with the origin at the top left.

\paragraph{Motion.}
\texttt{motion} compares the camera pose at the last second up to $t_q$ with the poses 1\,s and 2\,s earlier.
For each interval, it states the forward or backward, left or right and up or down movement in the earlier camera frame when it reaches 0.03\,m, and the turn to the left or right when it reaches $2^\circ$, \eg, \emph{``over the last 1 s you moved 0.08 m backward and turned 3\textdegree\ to the right''}.

\paragraph{Depth.}
\texttt{depth} reads the depth map of the latest 2\,fps frame up to $t_q$ and the detections of that frame with a score of at least 0.25, excluding people, hands and building surfaces such as walls and floors.
For up to 15 of them in decreasing score, the distance is the median depth in the central part of the box, the bearing follows from the box center and the camera intrinsics (\emph{straight ahead} within $10^\circ$), and the apparent width and height follow from the box size and the distance, \eg, \emph{``kettle: 1.1 m away, 39\textdegree\ to the left, about 0.2 m wide $\times$ 0.3 m tall in view''}.
The camera height above the floor is added when it lies between 0.3 and 2.5\,m.

\begin{figure*}[t]
  \centering
  \includegraphics[width=0.85\linewidth]{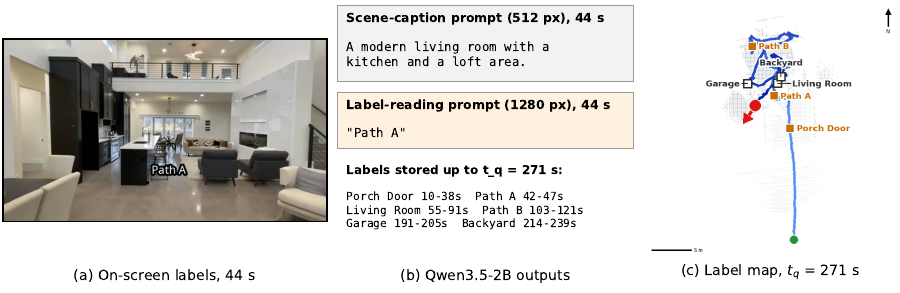}
  \caption{\textbf{Label Map Example.} (a) On-screen labels in an OVO-S-Bench video. (b) Qwen3.5-2B outputs with the scene-caption and label-reading prompts. (c) The label map at $t_q$.}
  \label{fig:label_map}
\end{figure*}

\begin{figure*}[t]
  \centering
  \setlength{\tabcolsep}{2pt}
  \begin{tabular}{@{}cccc@{}}
    \includegraphics[width=0.24\linewidth]{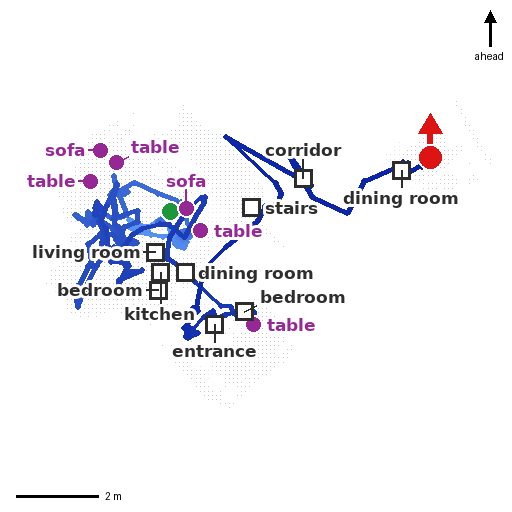} &
    \includegraphics[width=0.24\linewidth]{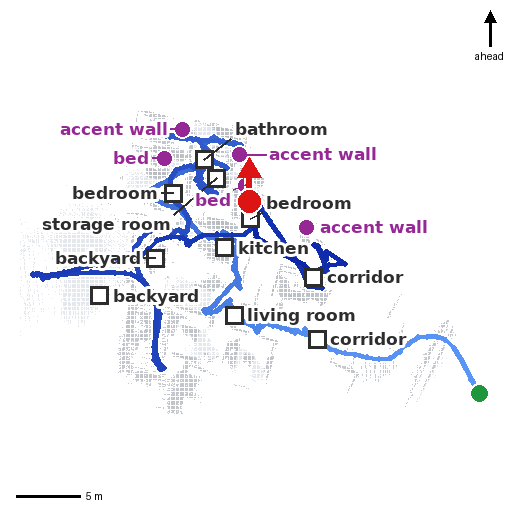} &
    \includegraphics[width=0.24\linewidth]{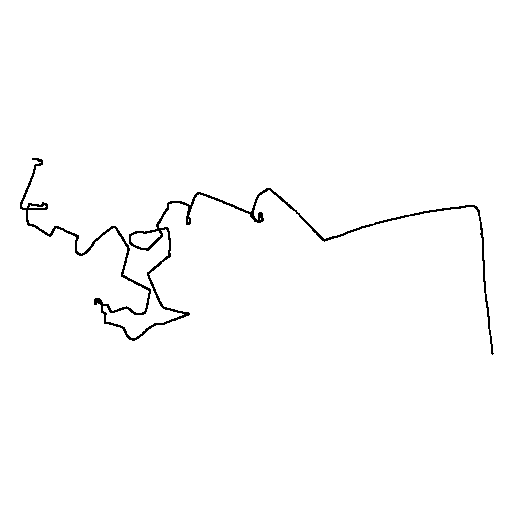} &
    \includegraphics[width=0.24\linewidth]{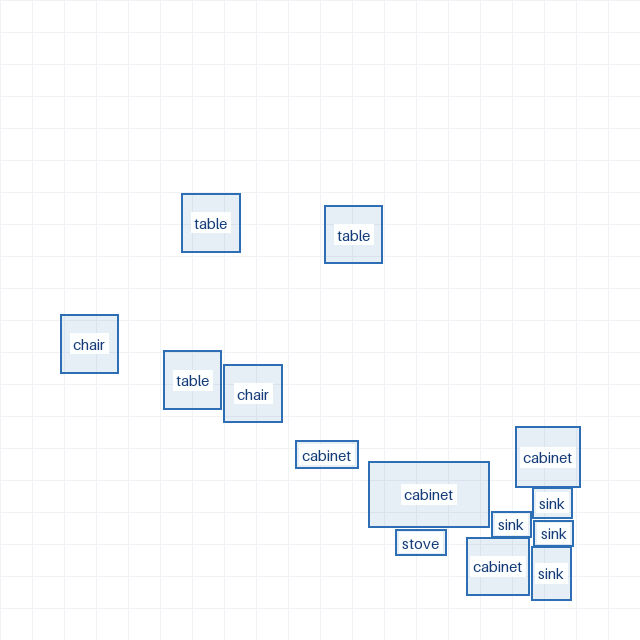} \\
    \footnotesize (a) General map (UCS) &
    \footnotesize (b) General map (OVO-S) &
    \footnotesize (c) L4.3: trajectory &
    \footnotesize (d) L4.3: layout
  \end{tabular}
  \caption{\textbf{Map Examples.} (a), (b) General maps on UCS-Bench and OVO-S-Bench. (c) L4.3 map for a path-shape question. (d) L4.3 map for an arrangement question.}
  \label{fig:map_types}
\end{figure*}

\paragraph{Places.}
\texttt{places} lists the last 25 place visits up to $t_q$ with their intervals, using the place names from the per-second captions and skipping seconds without a place, and ends with the current place, \eg, \emph{``Places visited so far \ldots: 0-143s kitchen. Now: kitchen.''}

\paragraph{Revisit.}
\texttt{revisit} collects the seconds before $t_q{-}15$\,s at which the camera was within 1\,m of the current position and $45^\circ$ of the current heading, merges seconds less than 3\,s apart into intervals, and lists the number of intervals and the last twelve.
Otherwise it states that the user has not been at this spot facing this way before.

\paragraph{Map.}
\label{sec:supp_map}
The \texttt{map} source renders spatial information from the memory at $t_q$, using only observations up to $t_q$.
The type of map and how it enters the answering input depend on what the question asks for.
\Cref{fig:label_map,fig:map_types} show the three types.
\begin{table*}[t]
  \centering
  \begin{minipage}[t]{\columnwidth}
  \centering
  \small
  \captionof{table}{\textbf{Temporal Evidence Retrieval Ablation.} The candidate windows are scored from frame embeddings, caption embeddings or both, and the windows are selected by the MLLM or fixed to the top three candidates. All variants use the same 60\,s limit on the total duration of candidate windows, and the spatial memory readouts are unchanged. Acc.: accuracy (\%). R@0.3: temporal evidence coverage (\%) as in \cref{tab:evret,tab:evspan}, computed for questions with $t_q-t_c>4$\,s. The shaded row is the default configuration of \method.}
  \label{tab:abl_where}
  \setlength{\tabcolsep}{3.5pt}
  \begin{adjustbox}{max width=\linewidth}
  \begin{tabular}{@{}ll|cc|cc@{}}
    \toprule
    \multirow{2}{*}{Candidates} & \multirow{2}{*}{Selection} & \multicolumn{2}{c|}{\cellcolor{ucsC}UCS-Bench} & \multicolumn{2}{c}{\cellcolor{ovoC}OVO-S-Bench} \\
    \cmidrule(lr){3-4}\cmidrule(l){5-6}
     &  & Acc. & R@0.3 & Acc. & R@0.3 \\   %
    \midrule
    \rowcolor{oursBlue}\multicolumn{1}{@{}>{\columncolor{oursBlue}[0pt][\tabcolsep]}l}{frame + caption} & MLLM & 46.8 & 20.3 & 53.88 & \multicolumn{1}{>{\columncolor{oursBlue}[\tabcolsep][0pt]}c@{}}{\textbf{25.9}} \\   %
    frame + caption & top-3 & 46.6 & \textbf{22.5} & 51.69 & 23.8 \\
    frame only & MLLM & 46.6 & 19.2 & \textbf{54.29} & 24.7 \\
    frame only & top-3 & 46.2 & 22.1 & 52.26 & 22.6 \\   %
    caption only & MLLM & \textbf{46.9} & 19.8 & 53.58 & 25.1 \\
    caption only & top-3 & 46.1 & 21.3 & 51.15 & 22.6 \\   %
    \bottomrule
  \end{tabular}
  \end{adjustbox}
  \end{minipage}\hfill
  \begin{minipage}[t]{\columnwidth}
  \centering
  \small
  \captionof{table}{\textbf{Spatial Memory Readout Ablation.} Each variant withholds one readout from the answering input when the planner selects it, keeping the rest of the plan. Without \texttt{map}, label and L4.3 map questions receive retrieved frames and text. The shaded row is the default configuration of \method.}
  \label{tab:abl_what}
  \setlength{\tabcolsep}{14pt}
  \begin{adjustbox}{max width=\linewidth}
  \begin{tabular}{@{}lcc}   %
    \toprule
    Variant & \multicolumn{1}{>{\columncolor{ucsC}[4pt][4pt]}c}{UCS-Bench} & \multicolumn{1}{>{\columncolor{ovoC}[4pt][4pt]}c}{OVO-S-Bench} \\
    \midrule
    \rowcolor{oursBlue}\multicolumn{1}{@{}>{\columncolor{oursBlue}[0pt][\tabcolsep]}l}{Full} & 46.8 & 53.88 \\   %
    w/o \texttt{objects} & 45.8 & 53.87 \\
    w/o \texttt{boxes} & 46.8 & \textbf{54.05} \\
    w/o \texttt{motion} & 47.0 & 53.81 \\
    w/o \texttt{depth} & 46.9 & 53.75 \\
    w/o \texttt{places} & 47.0 & 53.82 \\
    w/o \texttt{revisit} & 46.9 & 53.92 \\
    w/o \texttt{map} & \textbf{47.2} & 48.24 \\
    \bottomrule
  \end{tabular}
  \end{adjustbox}
  \end{minipage}
\end{table*}

The \emph{label map} (\cref{fig:label_map}) serves questions about on-screen names.
Some OVO-S-Bench videos overlay text labels that name places, paths and objects, such as \emph{Porch Door} or \emph{Path A}, and the questions in subtasks 3.3, 4.1 and 4.2 refer to them by these names.
These names are not reliably recovered by the fixed-vocabulary detector or the scene captions, and in \cref{fig:label_map} the scene caption describes the room without mentioning \emph{Path A}, whereas the label-reading prompt extracts it.
The recognized labels and their observation times are stored in memory (\cref{sec:supp_memory}, \Cref{tab:prompt_mem}).
Place labels are positioned at the mean camera location during their observations, and object labels 2\,m ahead along the camera heading.
The resulting north-up map draws the labels named in the question and options along the camera trajectory, with places as squares and doors and paths in orange.
When the planner selects \texttt{map} and the map contains a label named in the question, the answering MLLM receives this map without video frames or spatial memory text, which applies to 247 questions.

The \emph{L4.3 map} (\cref{fig:map_types}c, d) serves the 53 L4.3 questions, which ask about the shape of the traveled path or the arrangement of objects, and is used for all of them.
Path-shape questions on driving videos receive a trajectory-only map, and arrangement questions on indoor scans receive the remembered objects named in the plan as labeled boxes without the trajectory.
These maps have no scale, and the trajectory map is rotated so that the initial heading points up.
Each comes with a one-sentence description of how it is drawn and is given together with the four option images, without the retrieved frames and spatial memory text.

The \emph{general map} (\cref{fig:map_types}a, b) is rendered for all other questions only when the planner selects \texttt{map} (1,556 on UCS-Bench and 303 on OVO-S-Bench), and is added to the usual retrieved frames, captions and spatial memory text.
It is rotated so that the current heading points up and shows the camera trajectory as a blue line from the start (green) to the current pose (red dot and arrow), the visited places as squares and the relevant remembered objects as purple dots at their last known positions.
Depth points of 0.1\,m floor cells seen in at least three frames are drawn as light-gray dots.
An entry matches when one of its three most frequent labels contains a plan object name, is contained in it or differs from it only in the plural, and it is drawn when it has been seen for at least one second if $t_q < 120$\,s and for at least three seconds otherwise, up to four entries per name and fifteen in total.
Without a selected \texttt{map}, no map is provided.
The label and general maps are fitted to the space walked so far, so their scale bars differ between maps, and a question asked before the reconstruction has a usable trajectory gets no such map.
Both come with a short legend in the memory text that lists the drawn places and objects with the times they were seen.

\subsection{Answer}
The answering MLLM follows each benchmark's official prompt, output token limit (32 for UCS-Bench and 1,024 for OVO-S-Bench) and answer parser (\Cref{tab:prompt_answer}).
The memory text is inserted at a fixed position, after the instructions and before the question for UCS-Bench, and after the options and before the instructions for OVO-S-Bench.
Its blocks follow a fixed order: frame timestamps, \texttt{objects}, map legend, \texttt{motion}, \texttt{depth}, \texttt{revisit}, \texttt{places}, \texttt{boxes}, the planning \texttt{target} (\emph{``What to determine: \ldots''}) and captions from the retrieved frames.
Each block is included only when it applies, and the spatial memory readouts follow the sources selected by the planner.

For non-uniformly sampled frames, the frame-time block lists their timestamps, and the UCS-Bench instruction referring to uniform sampling is updated accordingly.
For questions answered from a map without video frames (label and L4.3 maps), the opening instruction is replaced with the corresponding map-only instruction in \Cref{tab:prompt_answer}.

\section{Additional Experiments}
\label{sec:supp_ablation}
\label{sec:supp_results}
\setcounter{topnumber}{1}   %
\begin{table}[t]   %
  \centering\small
  \caption{\textbf{Spatial Memory Gains with Uniform and Retrieved Frames.} Accuracy (\%) with the same frames without (--) and with (+) the memory text and maps, in the default configuration under $B{=}12$k. For map-only questions, the retrieved-frames variant without memory replaces the map with frames retrieved for the same question. OVO-S-Bench levels are official averages.}
  \label{tab:memgain_full}
  \setlength{\tabcolsep}{3.2pt}
  \begin{adjustbox}{max width=\linewidth}
  \begin{tabular}{@{}lcccccc@{}}
    \toprule
    & \multicolumn{3}{c}{Uniform 32} & \multicolumn{3}{c}{Retrieved (\method)} \\
    \cmidrule(lr){2-4}\cmidrule(l){5-7}
    Category & -- & + & $\Delta$ & -- & + & $\Delta$ \\
    \midrule
    \rowcolor{ucsC}\multicolumn{7}{@{}l}{\textit{UCS-Bench}} \\
    Ego-centric & 29.8 & 40.4 & +10.7 & 37.1 & 42.6 & +5.5 \\
    Relative & 38.1 & 41.9 & +3.8 & 44.6 & 44.7 & +0.1 \\
    Distance & 44.9 & 49.8 & +5.0 & 49.4 & 52.3 & +3.0 \\
    Reachability & 50.9 & 53.0 & +2.1 & 56.5 & 58.4 & +1.8 \\
    My traj. & 48.8 & 51.8 & +3.0 & 50.5 & 51.9 & +1.4 \\
    Obj.\ traj. & 54.2 & 54.7 & +0.5 & 57.2 & 59.3 & +2.1 \\
    Obj.\ category & 50.5 & 51.4 & +0.9 & 52.1 & 53.7 & +1.6 \\
    Obj.\ quantity & 31.0 & 32.3 & +1.3 & 33.2 & 34.2 & +1.0 \\
    \textbf{Overall} & 41.3 & 44.5 & +3.2 & 45.1 & 46.8 & +1.7 \\
    \midrule
    \rowcolor{ovoC}\multicolumn{7}{@{}l}{\textit{OVO-S-Bench}} \\
    L1 Instant.\ ego.\ perc. & 52.3 & 55.9 & +3.6 & 61.8 & 63.3 & +1.4 \\
    L2 Context tracking & 48.1 & 50.5 & +2.4 & 49.4 & 50.0 & +0.5 \\
    L3 Gen.\ spatial reas. & 47.1 & 50.6 & +3.5 & 46.4 & 55.5 & +9.1 \\
    L4 Alloc.\ spatial map. & 36.5 & 39.1 & +2.7 & 31.7 & 46.8 & +15.1 \\
    \textbf{Overall} & 46.0 & 49.1 & +3.1 & 47.3 & 53.9 & +6.5 \\
    \bottomrule
  \end{tabular}
  \end{adjustbox}
\end{table}

\subsection{Retrieval Ablation}
\Cref{tab:abl_where,tab:abl_what} examine the two retrieval paths described in \cref{sec:supp_retrieve}.
\Cref{tab:abl_where} varies the embeddings used to score candidate windows and whether the MLLM selects windows or the top three candidates are used directly.
\Cref{tab:abl_what} withholds one spatial memory readout at a time when selected by the planner, while keeping the rest of the plan unchanged.

In \Cref{tab:abl_where}, directly selecting the top three candidates achieves higher temporal evidence coverage (R@0.3) on UCS-Bench, but MLLM-based selection consistently yields higher answer accuracy across both benchmarks.
On OVO-S-Bench, MLLM selection also generally improves R@0.3.
Combining frame and caption embeddings achieves the highest R@0.3 among MLLM-selected variants on both benchmarks (20.3\% on UCS-Bench and 25.9\% on OVO-S-Bench), while maintaining comparable answer accuracy to the single-embedding variants.

In \Cref{tab:abl_what}, withholding \texttt{map} reduces OVO-S-Bench accuracy by 5.6 points, primarily because the 300 questions using label or L4.3 maps instead receive retrieved frames and captions.
On UCS-Bench, withholding general maps increases accuracy to 47.2\% (\cref{sec:supp_mapsel}).
Withholding \texttt{objects} reduces UCS-Bench accuracy by 1.0 point, while the other readouts change accuracy by at most 0.2 points.

\subsection{Contributions of Spatial Memory}
\begin{table}[t]   %
  \centering\small
  \caption{\textbf{Contributions of Captions and Spatial Memory.} Accuracy (\%) when the retrieved frames are given alone, with the frame captions and the target sentence, and with the spatial memory readouts and maps added (the full model) under $B{=}12$k. Blocks are removed from the input of the full model without changing the frames. $\Delta$ is the change from the previous column. OVO-S-Bench levels are official averages.}
  \label{tab:semstep}
  \setlength{\tabcolsep}{3.2pt}
  \begin{adjustbox}{max width=\linewidth}
  \begin{tabular}{@{}lccccc@{}}
    \toprule
    & Retrieved & \multicolumn{2}{c}{+ Captions, target} & \multicolumn{2}{c}{+ Spatial memory (full)} \\
    \cmidrule(lr){3-4}\cmidrule(l){5-6}
    Category & frames & Acc. & $\Delta$ & Acc. & $\Delta$ \\
    \midrule
    \rowcolor{ucsC}\multicolumn{6}{@{}l}{\textit{UCS-Bench}} \\
    Ego-centric & 37.1 & 38.7 & +1.6 & 42.6 & +3.8 \\
    Relative & 44.6 & 42.0 & $-$2.6 & 44.7 & +2.7 \\
    Distance & 49.4 & 50.5 & +1.1 & 52.3 & +1.9 \\
    Reachability & 56.5 & 59.0 & +2.4 & 58.4 & $-$0.6 \\
    My traj. & 50.5 & 52.7 & +2.2 & 51.9 & $-$0.8 \\
    Obj.\ traj. & 57.2 & 59.3 & +2.1 & 59.3 & +0.0 \\
    Obj.\ category & 52.1 & 53.8 & +1.7 & 53.7 & $-$0.1 \\
    Obj.\ quantity & 33.2 & 34.3 & +1.1 & 34.2 & $-$0.1 \\
    \textbf{Overall} & 45.1 & 46.1 & +1.0 & 46.8 & +0.7 \\
    \midrule
    \rowcolor{ovoC}\multicolumn{6}{@{}l}{\textit{OVO-S-Bench}} \\
    L1 Instant.\ ego.\ perc. & 61.8 & 62.5 & +0.7 & 63.3 & +0.7 \\
    L2 Context tracking & 49.4 & 49.1 & $-$0.3 & 50.0 & +0.9 \\
    L3 Gen.\ spatial reas. & 46.4 & 47.5 & +1.1 & 55.5 & +8.0 \\
    L4 Alloc.\ spatial map. & 31.7 & 33.1 & +1.4 & 46.8 & +13.7 \\
    \textbf{Overall} & 47.3 & 48.0 & +0.7 & 53.9 & +5.8 \\
    \bottomrule
  \end{tabular}
  \end{adjustbox}
\end{table}
\newcounter{tabbaseF}
\begin{table}[t]
{\renewenvironment{table}[1][]{}{\par}%
\begin{table}[t]
  \centering\small
  \caption{\textbf{Frame Selection and Spatial Memory under Different Map Handling.} OVO-S-Bench accuracy (\%) of the four settings of \cref{tab:ablation}. OVO-S-Bench has 300 map questions, 247 referring to on-screen labels and the 53 L4.3 questions. M.: spatial memory. \emph{Default}: as in \cref{tab:ablation}, only the settings with memory use maps. \emph{Fixed map ans.}: the answers of all settings on the map questions are replaced with those of \method. \emph{No map Q.}: the map questions are removed, and since three subtasks then keep only 1--35 questions, the question-weighted accuracy is reported instead of the subtask average.}
  \label{tab:x2_variants}
  \setlength{\tabcolsep}{2.3pt}
  \begin{tabular}{@{}l|cc|cc|cc@{}}
    \toprule
     & \multicolumn{2}{c|}{Default} & \multicolumn{2}{c|}{Fixed map ans.} & \multicolumn{2}{c}{No map Q.} \\
     & \multicolumn{2}{c|}{\scriptsize 1,722 Q., subtask avg.} & \multicolumn{2}{c|}{\scriptsize 1,722 Q., subtask avg.} & \multicolumn{2}{c}{\scriptsize 1,422 Q., accuracy} \\
    \cmidrule(lr){2-3}\cmidrule(lr){4-5}\cmidrule(l){6-7}
    Setting & w/o M. & w/ M. & w/o M. & w/ M. & w/o M. & w/ M. \\
    \midrule
    Uniform   & 46.00 & 49.05 & 49.85 & 51.48 & 48.38 & 51.41 \\
    Retrieved & 47.35 & 53.88 & 52.96 & 53.88 & 54.57 & 55.34 \\
    \bottomrule
  \end{tabular}
\end{table}
\par
\setcounter{tabbaseF}{\value{table}}%
\vspace{10pt}
\setcounter{table}{\numexpr\value{tabbaseF}+1\relax}%
\begin{table}[!t]
  \centering
  \footnotesize
  \setlength{\tabcolsep}{5pt}   %
  \caption{\textbf{Generalization Across Answering MLLMs.} Accuracy (\%). Only the answering MLLM is replaced, and planning and window selection use Qwen3.5-9B.}
  \label{tab:mllm_swap}
  \begin{tabular}{@{}llcc@{}}
    \toprule
    MLLM & Input & \cellcolor{ucsC}UCS-Bench & \multicolumn{1}{>{\columncolor{ovoC}[\tabcolsep][0pt]}c@{}}{OVO-S-Bench} \\   %
    \midrule
    \multirow{2}{*}{Qwen3-VL-8B} & Uniform 32 frames & 41.4 & 43.41 \\
     & \method & 44.4 & 50.54 \\
    \midrule
    \multirow{2}{*}{InternVL-3.5-8B} & Uniform 32 frames & 43.6 & 44.62 \\
     & \method & 45.5 & 49.05 \\
    \midrule
    \multirow{2}{*}{Qwen3.5-27B} & Uniform 32 frames & 48.6 & 52.60 \\
     & \method & 53.0 & 57.71 \\
    \midrule
    \multirow{2}{*}{Qwen3.5-9B} & Uniform 32 frames & 41.3 & 46.00 \\
     & \method & 46.8 & 53.88 \\
    \bottomrule
  \end{tabular}
\end{table}
\par}%
\end{table}
\begin{table}[t]
{\renewenvironment{table}[1][]{}{\par}%
\setcounter{table}{\value{tabbaseF}}%
\begin{table}[t]
\centering
\caption{\textbf{Temporal Evidence Coverage by Clue Age.} Questions are grouped by clue age $t_q - t_c$ as in \Cref{tab:evret}. R@0.3: percentage of questions for which at least one span of consecutive input frames (frames at most 1\,s apart form a span) has a temporal IoU of at least 0.3 with the annotated evidence. \method\ gives 2.1 and 1.8 spans per question on average on UCS-Bench and OVO-S-Bench, whereas the 32 uniform frames form about 27 short spans. DirectMe uses the keyframes of its retrieved scene-graph nodes exactly as fed to its MLLM by the released code. Map-only questions and questions without valid evidence annotations are excluded.}
\label{tab:evspan}
\footnotesize
\setlength{\tabcolsep}{3pt}
\begin{tabular}{lrrrrr}
\toprule
Clue age & \#Q & Recent 4 & Uniform 32 & DirectMe & \method \\   %
\midrule
\rowcolor{ucsC}\multicolumn{6}{l}{\textit{UCS-Bench}} \\
within 4\,s & 2,398 & 38.7 & 22.1 & 15.5 & \textbf{41.7} \\
4--30\,s & 2,394 & 0.0 & 13.7 & 11.4 & \textbf{23.9} \\
30\,s--2\,min & 1,239 & 0.0 & 6.1 & 5.2 & \textbf{20.0} \\
2--10\,min & 1,434 & 0.0 & 3.2 & 5.9 & \textbf{15.8} \\
over 10\,min & 642 & 0.0 & 2.3 & 5.0 & \textbf{17.6} \\
all & 8,107 & 11.4 & 12.3 & 10.2 & \textbf{26.6} \\
\midrule
\rowcolor{ovoC}\multicolumn{6}{l}{\textit{OVO-S-Bench}} \\
within 4\,s & 1,181 & \textbf{72.5} & 60.8 & 7.4 & 55.7 \\
4--30\,s & 90 & 0.0 & 8.9 & 2.2 & \textbf{27.8} \\
30\,s--2\,min & 45 & 0.0 & 0.0 & 4.4 & \textbf{24.4} \\
2--10\,min & 68 & 0.0 & 8.8 & 0.0 & \textbf{23.5} \\
over 10\,min & 36 & 0.0 & 13.9 & 11.1 & \textbf{27.8} \\
all & 1,420 & \textbf{60.3} & 51.9 & 6.7 & 50.7 \\
\bottomrule
\end{tabular}
\end{table}
\par
\vspace{10pt}
\setcounter{table}{\numexpr\value{tabbaseF}+2\relax}%
\begin{table}[t]
  \centering
  \small
  \caption{\textbf{Evidence Overlap under a Smaller Budget.} Results on the 6,030 UCS-Bench questions whose answering input is reduced from $B{=}$12k to 4k and that have a valid evidence interval. Frame hit: at least one input frame falls inside the annotated evidence interval, which is looser than the span-level R@0.3 of \cref{tab:evspan}. Corrected / regressed: questions answered correctly only at 4k / only at 12k.}
  \label{tab:budget_evhit}
  \setlength{\tabcolsep}{7pt}   %
  \begin{tabular}{@{}lrcc@{}}
    \toprule
    Frame hit & \#Q & Acc.\ 12k $\rightarrow$ 4k & Corr.\,/\,Regr. \\
    \midrule
    hit $\rightarrow$ hit   & 3,280 & 47.50 $\rightarrow$ 47.62 & 200\,/\,196 \\
    hit $\rightarrow$ miss  &   791 & 43.11 $\rightarrow$ 41.47 &  40\,/\,53 \\
    miss $\rightarrow$ miss & 1,959 & 39.36 $\rightarrow$ 40.84 & 117\,/\,88 \\
    \bottomrule
  \end{tabular}
\end{table}
\par}%
\end{table}
\Cref{tab:memgain_full} extends \Cref{tab:memgain} to uniform frames, and with uniform frames instead of the retrieved ones, the gain of the memory on ego-centric positions reaches 10.7 points.
\Cref{tab:semstep} separates the frame captions from the spatial memory.
Starting from the retrieved frames, we first add only the frame captions and the target sentence, and then the spatial memory readouts and maps, which gives the full model.
For the questions that the full model answers from the map alone, the caption variant uses the frames of the retrieved-frames variant with their captions.
The captions and the target sentence add 1.0 point on UCS-Bench and 0.7 points on OVO-S-Bench, and the spatial memory adds a further 0.7 and 5.8 points.
The gain of the spatial memory concentrates on ego-centric positions (+3.8), relative positions (+2.7), generative spatial reasoning (+8.0) and allocentric mapping (+13.7), whereas the captions help trajectories and reachability more.
On relative positions the captions alone lower the accuracy by 2.6 points, and the spatial memory recovers it.
\Cref{tab:x2_variants} repeats the comparison of frame selection and spatial memory in \Cref{tab:ablation} on OVO-S-Bench under three ways of handling the map questions.
When the 300 map questions are removed, the memory still adds 3.0 points to uniform frames but only 0.8 points to retrieved frames, against 4.0 points over all questions in question-weighted accuracy.
Most of the memory gain of \method\ on OVO-S-Bench therefore comes from the map questions.
\subsection{Coverage of Annotated Temporal Evidence}
\label{sec:supp_evspan}
\Cref{tab:evspan} compares the frames provided to the answering MLLM with the temporal evidence annotated by each benchmark, clipped to $[0,t_q]$.
On UCS-Bench, the R@0.3 of uniform frames decreases from 13.7\% to 2.3\% as the clue age increases from 4--30\,s to over 10\,min.
In contrast, \method\ maintains an R@0.3 of 15.8--17.6\% for evidence more than two minutes old on UCS-Bench and 23.5--27.8\% on OVO-S-Bench.

On OVO-S-Bench, recent-frame sampling is particularly effective for evidence within the last four seconds.
This group accounts for 83\% of the evaluated OVO-S-Bench questions (1,181 of 1,420), where the four most recent frames achieve a higher R@0.3 than \method\ (72.5\% vs.\ 55.7\%).
\method\ selects the evidence source from the question alone.
Among these 1,181 questions, it selects only \texttt{recent} for 578 and achieves an R@0.3 comparable to the recent frames (94.1\% vs.\ 94.8\%).
For the remaining 603 questions, which retrieve earlier windows, its R@0.3 is lower (18.9\% vs.\ 51.1\%), although its input frames cover a larger fraction of the annotated evidence duration on average (61.6\% vs.\ 51.1\%).

\subsection{Generalization Across Answering MLLMs}
\Cref{tab:mllm_swap} keeps the memory, the planner and the window selection of Qwen3.5-9B and replaces only the answering MLLM.
\method\ improves Qwen3-VL-8B~\cite{bai2025qwen3} by 3.0 and 7.13 points and InternVL-3.5-8B~\cite{wang2025internvl3_5} by 1.9 and 4.43 points over their own 32 uniform frames on UCS-Bench and OVO-S-Bench, so the memory and the selected evidence transfer to other MLLMs.
With the larger Qwen3.5-27B as the answering MLLM, \method\ reaches 53.0 and 57.71, which is 4.4 and 5.11 points above the 32 uniform frames of the same model, so the gain remains with a stronger answering MLLM.

\subsection{Smaller Answering Budgets}
\label{sec:supp_budget_why}
We examine why the accuracy stays stable when $B$ is lowered from 12k to 4k (\Cref{tab:budget}).
The budget only reassembles the frames (\cref{sec:supp_ground}): the plan and the selected windows are the same, and each window receives fewer consecutive seconds around its peak.
Of the 8,114 UCS-Bench questions, the input of 6,036 is reduced at 4k.
The others take the recent, map or uniform routes or already fit within 4k.
Because only the frames are reduced and at least four are kept, the input still exceeds 4k for 595 of the 9,836 questions (582 on UCS-Bench and 13 on OVO-S-Bench, at most 6,308 tokens), 389 of them after the reduction and 206 that already have four frames.
At 6k this happens for three questions and at 8k for none, and no input exceeds the default 12k.
The 4k and 6k budgets of \Cref{tab:budget} are therefore targets rather than strict caps.
On these questions the frames fall from 30.9 to 9.4 on average, yet at least one frame remains in 99.88\% of the selected windows, and every selected window keeps a frame for 99.75\% of the questions.
We count a question as a frame hit when at least one of its input frames falls inside the annotated evidence interval (clipped to $[0, t_q]$).
This is looser than R@0.3 (\cref{tab:evret,tab:evspan}), which requires a span of consecutive input frames with a temporal IoU of at least 0.3.
The frame hit rate drops from 67.5\% to 54.4\%, and \Cref{tab:budget_evhit} groups the questions by how it changes.
The 791 questions that lose the evidence lose 1.64 points (13 more regressions than corrections), whereas the 1,959 questions whose frames miss the evidence under both budgets gain 29 net corrections, and the questions that keep the evidence are nearly unchanged.
These groups explain why the overall accuracy stays stable despite the large reduction of visual input, but they do not show that removing frames outside the evidence improves reasoning: the gain may also come from other changes in the visual context or in the behavior of the MLLM.
The overlap considers the timestamps of the input frames only, not whether the captions, the memory text or the map contain the evidence.
Six questions are excluded from the grouping because their official evidence interval is missing (four) or has its start after its end (two).
They are kept in the accuracy, where one of them changes from wrong to correct.
We keep 12k as the default because it is an upper bound on the answering input derived from the one-second target of Flash-VStream (\cref{sec:supp_budget}), not a tuned operating point.
\Cref{tab:budget} shows that smaller budgets can be used for lower latency.

\subsection{Tool-Augmented Spatial Agent}
\label{sec:supp_agents}
\begin{table}[t]   %
  \centering
  \footnotesize
  \setlength{\tabcolsep}{2.6pt}
  \caption{\textbf{Comparison with a Tool-Augmented Spatial Agent.} All rows use Qwen3.5-9B. Accuracy (\%), average answering-input tokens, and average complete-response latency (s) on one H200 GPU, all over the 1,199-question pool (800 UCS-Bench and 399 OVO-S-Bench questions). Qwen3.5-9B: 64 uniform frames on UCS-Bench and 128 on OVO-S-Bench. Qwen3.5-9B-online: 32 uniform frames (\cref{sec:supp_budget}). \# Frames for SpatialClaw counts the key frames given to its agent.}
  \label{tab:agent_compare}
  \begin{tabular}{@{}lc ccc ccc@{}}
    \toprule
    & & \multicolumn{3}{c}{\cellcolor{ucsC}UCS-Bench} & \multicolumn{3}{c}{\cellcolor{ovoC}OVO-S-Bench} \\
    \cmidrule(lr){3-5}\cmidrule(l){6-8}
    Method & \# Frames & Acc. & \# Tok. & Time & Acc. & \# Tok. & Time \\
    \midrule
    Qwen3.5-9B & 64 / 128 & 39.9 & 11.8k & 0.87 & 44.79 & 20.0k & 1.39 \\
    Qwen3.5-9B-online & 32 & 40.6 & 6.3k  & 0.47 & 46.16 & 5.2k  & 0.35 \\
    SpatialClaw~\cite{cho2026spatialclaw} & $\le$32 & 42.9 & 37.9k & 670 & 52.64 & 31.9k & 447 \\
    \method & $\le$32 & 46.1 & 7.1k & 1.25 & 54.10 & 3.8k & 0.98 \\
    \bottomrule
  \end{tabular}
\end{table}

\label{sec:supp_bl_spatialclaw}
We run the released SpatialClaw~\cite{cho2026spatialclaw} code with Qwen3.5-9B, served by vLLM, as the MLLM of all its roles, with thinking enabled and a temperature of 0.6.
Its agent settings are kept at their defaults, at most 30 steps and 32 key frames shown to the main agent, and its GPU tools, DA3-Nested-Giant-Large-1.1 reconstruction and SAM~3 segmentation, run on the same H200 GPU.
For each question, the video is cut at $t_q$ so that frame extraction and tracking see only $[0, t_q]$, and the frames are extracted at 1\,fps.
The prompt states that the last frame is the current moment, the option images of OVO-S-Bench L4.3 are given as reference images, and the answer is scored by exact match of the option letter.
Questions are answered one at a time on the 1,199-question pool, and the complete-response latency runs from the question to the returned answer.

\Cref{tab:agent_compare} compares SpatialClaw with Qwen3.5-9B-online and \method\ on the same pool.
SpatialClaw achieves 42.9\% on UCS-Bench and 52.64\% on OVO-S-Bench, compared with 40.6\% and 46.16\% for 32 uniform frames, but remains below \method\ (46.1\% and 54.10\%).
To answer one question, it calls the MLLM 22.3 and 18.9 times and its GPU tools 132 and 71 times on average.
Its final answering call alone reads 37.9k and 31.9k input tokens, and all calls together read 448k and 346k.
A question takes 670\,s and 447\,s on average (248\,s and 153\,s in the median), more than 450 times the complete-response latency of \method.
\method\ instead builds its memory while the stream arrives and answers in 1.25\,s and 0.98\,s with 7.1k and 3.8k answering-input tokens.

\subsection{Map Selection and Latency}
\label{sec:supp_mapsel}
When the planner selects \texttt{map}, \method\ generally provides a map alongside temporal evidence and other spatial memory readouts.
For two OVO-S-Bench question groups, the map content and input format are adapted to the task (\cref{sec:supp_map}).
For 247 questions referring to on-screen labels, the map shows recognized names at their observed locations and is provided without video frames.
For 53 L4.3 questions, the L4.3 map is provided together with the option images.
For other questions, the map is included alongside temporal evidence and spatial memory readouts when selected by the planner (1,556 on UCS-Bench and 303 on OVO-S-Bench).

We evaluate a variant that retains the maps for these 300 OVO-S-Bench questions but excludes planner-selected maps for all other questions that would otherwise receive one, leaving all other inputs unchanged.
This improves overall accuracy from 46.84\% to 47.19\% on UCS-Bench and from 53.88\% to 54.01\% on OVO-S-Bench.
On the sampled pool of \cref{sec:supp_latency}, mean complete-response latency decreases from 1.25 to 1.04\,s and from 0.98 to 0.83\,s, respectively.
On the 1,556 UCS-Bench and 303 OVO-S-Bench questions that no longer receive a map, accuracy increases from 49.0\% to 50.8\% and from 47.5\% to 48.8\%, respectively.

These results indicate that including a planner-selected map does not consistently improve accuracy and incurs additional latency.
We retain the original map inclusion policy in our main results.

\subsection{Answering during Memory Construction}
\label{sec:supp_live}
The complete-response latencies in \cref{tab:ucs_main,tab:ovo_main} assume that the memory up to $t_q$ is already available, while \Cref{tab:construct} evaluates memory construction separately.
We further evaluate \method\ with both processes running concurrently on the four video streams used in \Cref{tab:construct}.
One H200 GPU processes incoming frames and updates the memory, while a second H200 GPU handles query-time MLLM calls.
Questions are issued at their original query times.
Upon question arrival, planning and query embedding computation begin immediately, as neither requires access to the memory.
Meanwhile, the system completes the memory updates, captions and embeddings up to $t_q$.
Once these are available, spatial memory readouts are rendered and candidate windows are scored.
Window selection, frame assembly and answering follow when the plan and retrieved evidence are ready.
\begin{table}[t]
  \centering
  \footnotesize
  \caption{\textbf{Response Latency during Concurrent Memory Construction.} Mean latency (s) over three runs on four video streams. Stream lag measures the delay until processing reaches $t_q$, memory export measures the time to make the memory up to $t_q$ available, and QA processing is the remaining time until answer completion. Total is the complete-response latency. Planning begins upon question arrival and may overlap with memory preparation. Only questions without overlapping processing intervals are included. \#Q denotes the number of measurements across the three runs.}
  \label{tab:live}
  \setlength{\tabcolsep}{4pt}
  \begin{tabular}{@{}lcccccc@{}}
    \toprule
    Video & \multicolumn{1}{c}{Length (s)} & \multicolumn{1}{c}{\#Q} & \shortstack[c]{Stream\\lag} & \shortstack[c]{Memory\\export} & \shortstack[c]{QA\\processing} & \multicolumn{1}{c}{Total} \\
    \midrule
    UCS 1 & 2,597 & 64 & 0.42 & 0.54 & 1.19 & 2.15 \\
    UCS 2 & 851 & 33 & 0.35 & 0.38 & 1.09 & 1.81 \\
    OVO-S 1 & 1,133 & 36 & 0.25 & 0.08 & 1.01 & 1.34 \\
    OVO-S 2 & 1,027 & 57 & 0.16 & 0.18 & 1.13 & 1.46 \\
    \midrule
    All & 5,608 & 190 & 0.30 & 0.31 & 1.12 & 1.73 \\
    \bottomrule
  \end{tabular}
\end{table}

We repeat the evaluation three times, including only questions that arrive when no other question is being processed and are answered before the next question arrives.
In total, we collect 190 latency measurements across the three runs.
\Cref{tab:live} divides the complete-response latency into three consecutive intervals.
For these measurements, the memory up to $t_q$ becomes available 0.61\,s after question arrival on average, comprising 0.30\,s of stream processing lag and 0.31\,s of memory export time.
The remaining query-time processing takes 1.12\,s, comparable to the complete-response latencies measured with a prebuilt memory in \cref{tab:ucs_main,tab:ovo_main} (1.25\,s and 0.98\,s), giving a mean complete-response latency of 1.73\,s (2.04\,s on UCS-Bench and 1.42\,s on OVO-S-Bench).
Planning takes 0.30\,s on average and finishes before memory availability for 77\% of the measurements, largely overlapping with memory preparation.

Taking every query time of the three runs instead, including those of the excluded questions, the memory up to $t_q$ becomes available after a median of 0.57\,s and at most 1.66\,s, the same statistic as the 0.56\,s and 1.5\,s reported for the run of \Cref{tab:construct}.
These results demonstrate that \method\ can construct spatial memory and answer questions concurrently at the incoming stream rate, although memory availability introduces additional response latency.

\setcounter{topnumber}{99}   %
\begin{figure*}[t]
  \centering
  \includegraphics[width=\textwidth]{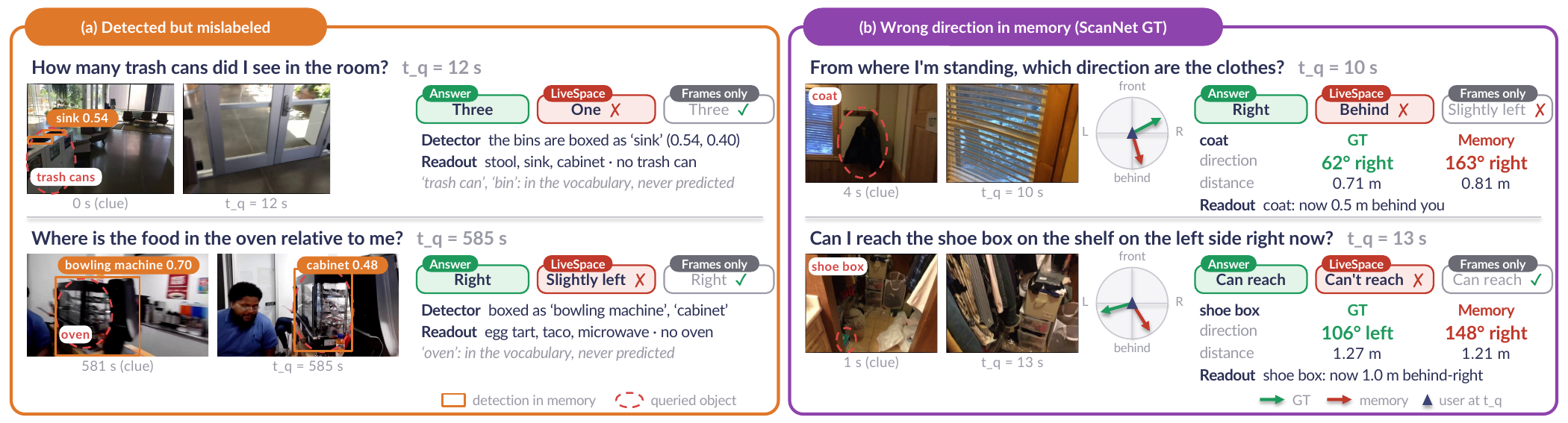}
  \caption{\textbf{Failure Cases of \method.} (a) The queried objects are detected but assigned incorrect labels, causing the memory readouts to return incorrectly labeled or unrelated objects. (b) On ScanNet examples, the estimated object distances remain close to those obtained from ground-truth depth and camera poses, while the relative directions differ substantially. Arrows indicate the ground-truth and estimated directions relative to the user at $t_q$. Rebuilding the memory from the same detections with ground-truth depth and poses corrects both predictions. \emph{Frames only} uses the same retrieved frames as \method, without spatial memory text or maps.}
  \label{fig:failure}
\end{figure*}

\section{Failure Cases}
\label{sec:supp_failure}
We examine cases where the spatial memory of \method\ leads to incorrect predictions.
\paragraph{Label errors.}
Incorrect labels from the open-vocabulary detector can propagate into the object memory and affect the query-time readout.
\Cref{fig:failure}a shows two cases where the detector identifies the queried object but labels it as \emph{sink} for trash cans or \emph{bowling machine} for an oven, although the correct names are in its vocabulary.
As a result, the readout lists incorrectly labeled or unrelated objects instead of the queried ones.
\method\ answers both questions incorrectly, whereas the same retrieved frames without memory yield correct answers.
\paragraph{Geometry errors.}
\method\ places objects in 3D using estimated depth and camera poses, so errors in these estimates can affect their positions relative to the user.
\Cref{fig:failure}b shows two cases from ScanNet, comparing the estimated spatial memory with ground-truth depth and poses.
Although the estimated distances remain close to the ground truth, the relative directions differ substantially.
Rebuilding the memory from the same detections with ground-truth depth and poses corrects both predictions.

\section{Limitations}
\label{sec:supp_limit}
\method\ relies on off-the-shelf models for object detection, depth estimation and camera pose estimation.
Errors in these components can propagate into the spatial memory and affect object association and spatial reasoning.
More computationally intensive perception models may improve memory quality, but our design prioritizes stream-rate memory construction and low-latency answering.
Evidence selection also relies on a frozen MLLM, and the sources selected by the planner are not always beneficial to final answer accuracy.
Withholding some selected readouts slightly improves accuracy in certain settings (\Cref{tab:abl_what}, \cref{sec:supp_mapsel}).
Finally, the memory retains past observations without pruning, so query-time export costs increase as the stream grows (\cref{sec:supp_causal}).
Longer deployments may benefit from selective memory consolidation or pruning.

\section{Prompts}
\label{sec:supp_prompts}
All model calls use greedy decoding with thinking disabled. Text in angle brackets is filled in per question, and ``...'' marks omitted text.

\subsection{Memory Construction}
Qwen3.5-2B captions one frame per second (at most 48 tokens) and, on the label-overlaid OVO-S-Bench videos, reads on-screen labels at 1\,fps (longer side at most 1280 pixels, at most 256 tokens).
\Cref{tab:prompt_mem} lists the prompts.
\begin{table}[!h]
  \caption{\textbf{Memory Construction Prompts.} Qwen3.5-2B scene captioning and on-screen label reading.}
  \label{tab:prompt_mem}
\noindent{\small\textbf{Scene caption prompt}}\par\vspace{1pt}
\begin{promptbox}
Describe the scene in this egocentric video frame in one short sentence (type of place and the main objects).
\end{promptbox}
\noindent{\small\textbf{On-screen label reading prompt}}\par\vspace{1pt}
\begin{promptbox}
Does this video frame contain annotation labels overlaid by an editor (short computer-rendered text tags placed on top of an object or an area, usually bright letters with a dark outline)? Ignore text that is naturally part of the scene (signs, posters, book titles, logos, screens, subtitles, watermarks, channel names). If yes, copy each tag's characters exactly and say what object or area it marks. Never invent a tag you cannot read. Answer only with JSON: {"has_overlay": true or false, "labels": [{"label": "<exact text>", "attached_to": "<object or area>"}]}.
\end{promptbox}
\end{table}

\subsection{Plan}
Qwen3.5-9B reads only the question, its answer options and $t_q$ (at most 200 output tokens). For L4.3, whose options are images, the option images are also given and one sentence is appended to the system prompt.
\Cref{tab:prompt_plan} lists the prompts.

\subsection{Window Selection}
Qwen3.5-9B sees W0 (the second before $t_q$) and up to seven candidate windows, each as one frame (longer side 336 pixels) and the nearest caption within 3\,s, and returns at most three windows (at most 60 output tokens).
\Cref{tab:prompt_win} lists the prompts.

\subsection{Answer}
The frozen MLLM receives each benchmark's official prompt, shown below, with the memory text inserted at the marked position.
Three further changes are made: on UCS-Bench, ``sampled uniformly from the start of the video'' becomes ``selected from the video so far'' when the frames are not uniform, and $N$ counts only video frames, not map images.
When a map is shown without video frames (label and L4.3 maps), the first sentence of the instructions is replaced by the map-only sentence below, and the note on L4.3 option images states that the first image is the map.
\Cref{tab:prompt_answer} lists the prompts.

The memory blocks are joined by blank lines in a fixed order: frame times, object memory, map legend, motion, depth, revisits, places, detector boxes, target sentence and window captions. Each block appears only when the plan uses it. The following excerpts are taken from actual inputs.
\Cref{tab:prompt_blocks} shows the excerpts.

\begin{table*}[p]
  \caption{\textbf{Plan Prompts.} Qwen3.5-9B planner, given only the question, its answer options and $t_q$.}
  \label{tab:prompt_plan}
\noindent{\small\textbf{Planner prompt}}\par\vspace{1pt}
\begin{promptframe}
\promptrole{SYSTEM}
\begin{lstlisting}[xleftmargin=1.5em]
You are the PLANNER of a question-answering system for an egocentric (first-person) video. You see ONLY the question and its options and the time it is asked t_q; you can NOT see the video. Do NOT answer. Reply with one short JSON line only:
{"target": "<what must be determined to pick an option, max 15 words>", "when": "<now | latest | past | whole>", "objects": ["<object names to look up, as an everyday-object detector would label them>"], "use": ["<memory sources from the list below>"]}
when — decide by WHERE the needed evidence lies, not by the words "now"/"current" in the question.
now: ONLY when the question itself points at the current view or the last few seconds: "in the current view/scene/frame", "in front of me", what I am doing right now, how the camera is moving or turning right now (current translation/rotation, visual flow), what just changed compared with the immediately preceding moment, a what-if about objects in the current view, or whether I can reach/touch something from where I stand.
latest: the current position or state of an object relative to me ("where is X relative to me", "which direction is X", "which is closer to me", "is X still on Y") — X may be out of view at t_q, so search the video so far for the last time X was seen.
Counting ("how many X ...") is NEVER now, even with "now" or "right now": the counted things are usually seen earlier and may be out of view at t_q — use latest for the current number, whole for counting over time.
past: a specific earlier moment or event (when I put X, what I saw after Y, the last time I entered a room). whole: the whole video so far (order of events, number of visits or turns, the path I walked, how to get to a place, coming back to a scene seen before).
Getting somewhere ("how should I go to X", "the quickest way to X") is NEVER now.
If unsure between now and latest, choose latest.
objects: up to 6, concrete nouns (include objects named in the question and its options); [] if none.
The solver can be given these memory sources (all from the video up to t_q):
- recent: the last 4 frames (the last few seconds)
- spread: frames sampled evenly over the whole video so far
- search: earlier frames retrieved by matching the question's objects and words
- objects: a list of remembered objects with when they were last seen and their 3D position relative to me now
- boxes: object boxes drawn on the recent frames
- motion: a log of my own camera movement (moving forward, turning left/right) over time
- depth: distances to the objects in the recent frames
- places: a timeline of which room or place I was in and when
- map: a top-down map of the rooms/places and the path I walked
- revisit: notes on when I came back to a place seen before
- map: a bird's-eye map of the space and the path I walked so far, marking the places and objects that the video names with on-screen text labels (e.g. "Room A", "Corridor B", "itemA", "building C"); it is shown alone, without video frames. Choose it for questions about routes, detours, reachability, directions, adjacency or layout between such labeled names
use: 1 to 4 sources whose information is needed to answer this question; include at least one frame source (recent, spread or search).
\end{lstlisting}
\vspace{4pt}\promptrole{USER}
\begin{lstlisting}[xleftmargin=1.5em]
The video so far runs from 0 to <t_q>s; the question is asked at t_q = <t_q>s.

Question: <question>
Options:
<A. ...>
\end{lstlisting}
\end{promptframe}
\noindent{\small\textbf{Appended for L4.3}}\par\vspace{1pt}
\begin{promptbox}
If the options are images (e.g. bird's-eye maps), list in "objects" every object that is drawn or named in them, so that their positions can be looked up in the memory.
\end{promptbox}
\end{table*}

\begin{table*}[p]
  \caption{\textbf{Window Selection Prompts.} Qwen3.5-9B picks at most three candidate windows.}
  \label{tab:prompt_win}
\noindent{\small\textbf{Window selection prompt}}\par\vspace{1pt}
\begin{promptframe}
\promptrole{SYSTEM}
\begin{lstlisting}[xleftmargin=1.5em]
You help a video question-answering system look back into the past of a first-person video. You are shown candidate moments from the video up to now, each as one frame and a short caption. Pick the moments that most likely contain the evidence needed to answer the question (at most 3, most useful first). W0 is the last few seconds before now. Reply with JSON only: {"pick": ["W2", "W5"]}
\end{lstlisting}
\vspace{4pt}\promptrole{USER}
\begin{lstlisting}[xleftmargin=1.5em]
Now is t=<t_q>s.

W0 (t=<t_q-1>s , just before now): <caption>
<image>

W1 (t=<t>s): <caption>
<image>
...

What must be determined: <planner target>
Question: <question>
Options:
<A. ...>
Which moments contain the evidence? JSON only.
\end{lstlisting}
\end{promptframe}
\end{table*}

\begin{table*}[p]
  \caption{\textbf{Answering Prompts.} The official prompt of each benchmark, with the memory blocks inserted at [memory blocks].}
  \label{tab:prompt_answer}
\noindent{\small\textbf{UCS-Bench answering prompt (official)}}\par\vspace{1pt}
\begin{promptbox}
You are an egocentric video QA assistant.
This is a multiple-choice question answering task based strictly on visual content.
You will see a sequence of frames sampled uniformly from the start of the video up to the question time <t_q> seconds.
Use only the frames as evidence to answer the question.

Rules:
- Rely only on visible evidence.
- Do not hallucinate unseen objects or actions.
- Use temporal reasoning if helpful.
- There is exactly one best answer.
- Only output a single uppercase letter (A, B, C, ...).
- Do not output any explanations or extra text.

Your job is to choose the option that best matches the visual content.

[memory blocks]

Question:
<question>

Options:
<A. ...>

There are <N> frames in temporal order.
Only output the letter of the best option (A, B, C, ...). Note that there is only one best option.
\end{promptbox}
\noindent{\small\textbf{OVO-S-Bench answering prompt (official)}}\par\vspace{1pt}
\begin{promptbox}
You are evaluating a video understanding task. Based on the video frames provided, answer the following multiple choice question.

Question: <question>

Options:
<A. ...>

[memory blocks]

Instructions:
- Respond with ONLY the letter of your answer (e.g., "A" or "B").
- Do not include any explanation or additional text.

Your answer:
\end{promptbox}
\noindent{\small\textbf{Map-only sentence}}\par\vspace{1pt}
\begin{promptbox}
You will not see any video frames; the first image is a bird's-eye map built from the video so far (described below), and any later images belong to the answer options. Use the map and the text below as the only evidence.
\end{promptbox}
\end{table*}

\begin{table*}[p]
  \caption{\textbf{Memory Blocks Inserted into the Answering Prompt.} Excerpts from actual inputs.}
  \label{tab:prompt_blocks}
\noindent{\small\textbf{Memory blocks (excerpts)}}\par\vspace{1pt}
\begin{promptbox}
The 32 frames are not evenly spaced; they are at 621.0s, 622.0s, ..., 758.0s of the video so far (the question is asked at <t_q>s).

Below is a spatio-temporal memory automatically built from the video so far by a perception system (objects tracked over time, where they stayed and moved, positions relative to your current viewpoint). It may be noisy or incomplete.

Current time: t=38s. You have walked about 22.3 m so far; your starting point is 6.2 m behind you, 0.7 m below eye level.
Where you were earlier (relative to you now): t=0s: 6.2 m behind you, 0.7 m below eye level; t=30s: 2.4 m to your left, 0.4 m below eye level.
Objects related to the question, found in the memory (3; positions relative to your current viewpoint):
- lamp | now 5.3 m to your left | seen t=3-24s (22s in total), last seen 14s ago | places it stayed: t=3-14s at 5.3 m to your left, 0.4 m above eye level; t=15-24s at 5.5 m to your left | moved at t=15s (0.3 m)
- ...
Other frequently seen objects (16):
- door | 3.2 m straight ahead, 0.4 m below eye level | t=0-37s, seen just now
- ...

The image right after the video frames is not a video frame: it is a bird's-eye map of the space seen so far, rotated so that the direction you face now points up: up = ahead of you now, right = your right, left = your left. Faint light-grey dots = walls, furniture and floor seen so far, thick blue line = the path you walked (lighter at the start, darker towards now), green dot = where the video started, large red dot with a red arrow = you now and the direction you face. White squares with a dark outline = places named from the per-second scene descriptions (may be noisy), each drawn where you were while there: kitchen (t=0-46s). Not found in the memory: tv, refrigerator.

Camera motion just before the question (from visual odometry): over the last 1 s you moved 0.08 m backward and turned 3° to the right; ...

Metric depth of the current view (monocular depth estimate at the query time; may be noisy).  Objects detected in the current frame: kettle: 1.1 m away, 39° to the left, about 0.2 m wide × 0.3 m tall in view; ...

Revisits: according to the camera trajectory, you have not been at this exact spot facing this way before.

Places visited so far (named from per-second scene captions; may be noisy): 0-143s kitchen. Now: kitchen.

Objects found by an automatic open-vocabulary detector in the frames above (labels can be wrong or missing; score = detector confidence; box = [x1, y1, x2, y2] in 0-1000 image coordinates, origin at the top-left):
frame at <t>s (detector at <t'>s): <label> <score> [x1, y1, x2, y2]; ...

What to determine: Locate the red knife and its position relative to the camera

Captions of the moments shown in the images (one per second, from the memory; consecutive duplicates removed):
[621-631s]
t=621s: In a kitchen, a person is chopping vegetables on a cutting board with a knife.
t=623s: In a kitchen, a person is chopping vegetables in a pot on the sink.
...
\end{promptbox}
\noindent{\small\textbf{Label-map legend (excerpt)}}\par\vspace{1pt}
\begin{promptbox}
The image right after the video frames is not a video frame: it is a bird's-eye map of the space seen so far, rotated so that the direction you faced at the start of the video points up (north). Faint light-grey dots = walls, furniture and floor seen so far, thick blue line = the path you walked (lighter at the start, darker towards now), green dot = where the video started, large red dot with a red arrow = you now and the direction you face. Named markers = the places and objects from the on-screen labels that the question mentions, each drawn where you were when its label was shown: Porch Gate (corridor/door/path, label shown at t=14-19s); Corridor A (corridor/door/path, label shown at t=27-33s); Room B (room, label shown at t=60-66s); ...
\end{promptbox}
\end{table*}

\clearpage

\end{document}